\documentclass[10pt,twocolumn,letterpaper]{article}

\usepackage[pagenumbers]{cvpr} %

\usepackage{adjustbox}
\usepackage{xcolor}
\definecolor{abworse}{HTML}{B3261E}  
\usepackage{array}
\usepackage{stfloats}  
\usepackage{placeins}  
\usepackage{cuted}  
\providecommand{\meanstd}[2]{\ensuremath{#1\,{\scriptstyle\pm #2}}}
\providecommand{\meanstdv}[2]{\begin{tabular}[t]{@{}c@{}}\ensuremath{#1}\\[-2pt]\ensuremath{\scriptstyle\pm #2}\end{tabular}}  

\newcommand{\ours}{RadGB\xspace}
\definecolor{radR}{HTML}{C62828}
\definecolor{radG}{HTML}{2E7D32}
\definecolor{radB}{HTML}{1565C0}
\newcommand{\oursTitle}{\textcolor{radR}{Rad}\textcolor{radG}{G}\textcolor{radB}{B}}
\newcommand{\georope}{AzRoPE\xspace}

\makeatletter
\renewcommand\paragraph{\@startsection{paragraph}{4}{\z@}{1mm \@plus 0.5mm \@minus 0.5mm}{-0.5em}{\normalfont\normalsize\bfseries}}
\makeatother

\definecolor{cvprblue}{rgb}{0.21,0.49,0.74}
\usepackage[pagebackref,breaklinks,colorlinks,allcolors=cvprblue]{hyperref}

\def\confName{CVPR}
\def\confYear{2027}
\newcommand{\projectpage}{\href{https://radgb.github.io}{\underline{project page}}}

\title{\oursTitle: Joint Radar-RGB Driving Video Generation, Rain or Shine}

\author{
\begin{tabular}[t]{@{}c@{}}
Merav Keidar$^{1*}$ \quad
Tzofi Klinghoffer$^{2*}$ \quad
Tomer Borreda$^{1}$ \quad
Or Litany$^{1,3}$
\\[0.6em]
$^{1}$Technion \qquad
$^{2}$MIT \qquad
$^{3}$NVIDIA
\\[0.3em]
{\small \textit{Project Page: \href{https://radgb.github.io}{\underline{https://radgb.github.io}}}}
\end{tabular}
}

\begin{document}\raggedbottom

\twocolumn[{%
\renewcommand\twocolumn[1][]{#1}%
\maketitle
\vspace{-6mm}
    \centering
    \captionsetup{type=figure}
    \includegraphics[width=1.0\textwidth]{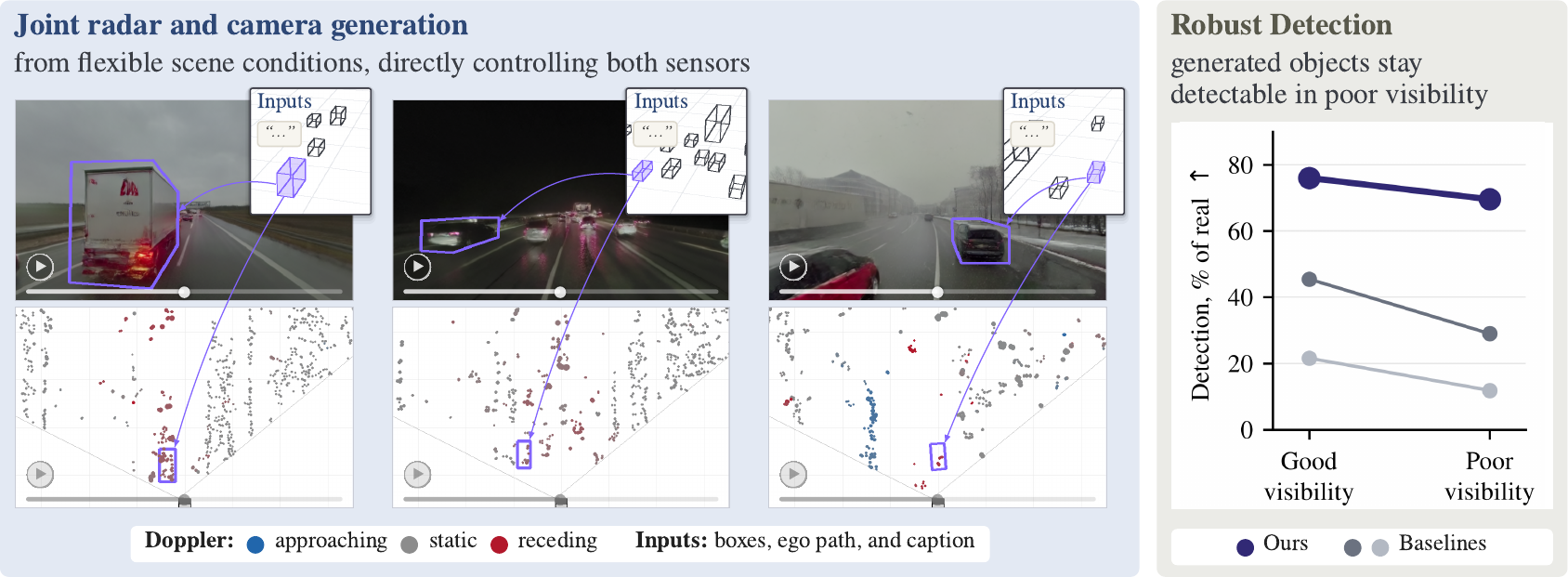}
    \captionof{figure}
    {
    We propose \textbf{\ours}, a single video diffusion model that jointly generates consistent radar and RGB video from flexible inputs: 3D boxes, ego trajectory, text, and/or camera frames. \textbf{Left:} Editable scene layouts directly control both sensors, with one object per scene linked in purple. \textbf{Right:} RGB-conditioned radar baselines struggle when poor visibility degrades their inputs. In contrast, \ours{} keeps generated objects detectable in rain or shine. From good to poor visibility, a camera--radar detector trained on real data retains 76\%$\rightarrow$70\% of its real-data score on our scenes, versus 45\%$\rightarrow$29\% and 22\%$\rightarrow$12\% for the two baselines. Videos are available on the \href{https://radgb.github.io}{\underline{project page}}.
    \label{fig:teaser}
    }
    \vspace{3mm}
}]

\begingroup
\renewcommand{\thefootnote}{*}
\footnotetext{\scriptsize Equal contribution.}
\endgroup

\maketitle
\begin{abstract}
Generative simulators for driving produce mostly camera video, leaving out radar, which measures range and radial velocity directly, even in darkness and glare, where cameras degrade.
Existing radar generators derive radar from camera or LiDAR data, so a radar scenario can be specified only through that sensor. In poor visibility, the camera carries too little of the scene to specify a safety-critical event such as a truck braking 50\,m ahead, and so does the radar derived from it.
We present \ours{}, to our knowledge the first generative model of joint camera and radar sequences.
The user describes a scene with any combination of 3D object boxes over time, ego trajectory, text, and camera frames, and \ours{} generates both sensors from it, keeping the radar tied to the scene even when the camera sees little.
Building on a pretrained video diffusion model, we find, strikingly, that video pretraining transfers to radar, which the model never saw, halving the Doppler error compared with random initialization.
On MAN TruckScenes, a camera--radar detector trained on real data keeps 70\% of its real-data mAP on our scenes in poor visibility, versus 29\% on scenes from a cascade of existing video and camera-to-radar generators retrained with the same inputs.
On nuScenes, with a different vehicle and radar, a camera--radar detector keeps 84\% on our scenes, versus 52\%.
Added to limited real data, our scenes improve fusion detection by 3.6 mAP, and editing the scene description changes both sensors.
Together, these results make it practical to train and test radar perception across scenarios and visibilities, specified directly rather than through a camera.

\end{abstract}    
\section{Introduction}
\label{sec:intro}

Generative simulators for driving produce mostly camera video~\cite{magicdrive,cosmosdrivedreams}, leaving out radar, which is robust to adverse weather and measures what cameras cannot: precise range and direct radial velocity via Doppler.
These strengths matter most in darkness, fog, and glare, where cameras degrade.
Critical events in these conditions are rare and dangerous to record, making them a natural target for simulation, which can train and test driving systems on controllable scenes that were never recorded~\cite{cosmosdrivedreams,unisim,drivearena}.

Existing radar generators derive radar from other sensors~\cite{radargen,radiff}. Deriving it from the camera keeps the two consistent but makes the radar controllable only through the camera: to simulate a new scene, the camera video must be generated first, and the radar can then be steered only through the video.
This process breaks exactly where radar matters most, since at night or in glare the camera shows little of the scene and can neither specify the scenario nor constrain the radar, leaving no practical way to test radar perception on, say, a truck braking 50\,m ahead in the dark.
Conditioning a radar generator on object boxes inverts the trade-off, recovering control but losing the camera, and with it everything the boxes do not describe, such as the road, the buildings, and unannotated traffic.

We present \ours{}, which generates camera and radar sequences jointly, in a single diffusion model, directly from a scene description.
The description may combine 3D object boxes over time, ego trajectory, text, and any number of camera frames, so the user specifies the scenario directly, and the radar, which attends to the camera in every layer, stays tied to the scene even when the camera sees little.

Paired camera and radar data is scarce, and unlike video, radar has no pretrained generator to start from.
We therefore build on a pretrained video diffusion model~\cite{sanavideo}, encoding radar as image-like bird's eye view (BEV) maps~\cite{radargen} with the same frozen variational autoencoder (VAE), so that one transformer denoises both sensors.
Strikingly, video pretraining transfers to radar, a modality the model never saw: compared with random initialization, it halves the Doppler error of a radar-only model while leaving object coverage unchanged (supp.\ \cref{sec:prior}).
Since radar measures motion directly, we generate it as a sequence rather than frame by frame, predicting ground-relative Doppler so that static structure reads zero however the ego vehicle moves.
An azimuth-aligned rotary embedding (\georope{}) further ties camera and radar tokens that look in the same direction.

We evaluate \ours{} on MAN TruckScenes~\cite{fent2024man} and nuScenes~\cite{caesar2020nuscenes}, generating clips of a front camera and the radar returns within its field of view.
On both, we compare camera-to-radar generation with RadarGen~\cite{radargen}, retrained to accept the same boxes and text as our model, and joint generation with \textit{cascades} that generate camera video from the scene description and then radar from that video.
On MAN TruckScenes, given the same real video, our radar has 7$\times$ lower Doppler error than RadarGen, and a camera--radar detector trained on real data reaches 80\% of its real-data mAP on our radar, versus 49\%.
In joint generation, our radar nearly doubles the F1 of the best cascade, and a radar detector reaches 76\% of its real-data mAP on it, versus 32\%.
This detector score holds in dark, twilight, and glare scenes, while on cascade radar it falls from 36\% in good to 24\% in poor visibility.
Running our own model as a cascade isolates what joint generation adds: the two are close in good visibility, but the cascade degrades in poor visibility.
Finally, we explore two downstream applications. First, adding our generated data to limited real data improves detector training, by 4.5 radar mAP and 3.6 fusion mAP. Second, our flexible conditions enable scene editing: changing the scene description changes both sensors together, for example making a car ahead brake sharply.

In summary, our contributions are:
\begin{enumerate}
    \item We introduce \ours{}, to our knowledge the first generative model of joint camera and radar sequences, conditioned on any combination of 3D boxes, ego trajectory, text, and camera frames, so that camera input becomes an option rather than a requirement.
    \item We show that a pretrained video model is a strong prior for radar, and that our radar, generated as a sequence with ground-relative Doppler, has a fraction of the Doppler and temporal errors of camera-to-radar generation, even from the same real video.
    \item We show that radar driven by the scene rather than the camera holds up where cameras degrade, in dark, twilight, and glare scenes. Generated scenes also improve detector training, and edits to the scene description take effect in both sensors.
\end{enumerate}

\vspace{1mm}
Code and visualizations of results across scenarios and visibilities are available on the \projectpage.

\section{Related work}
\label{sec:related_work}

\paragraph{Radar simulation and generation.}
Radar simulation is gaining attention for developing and evaluating autonomous driving systems. Reconstruction-based methods render dense radar measurements from novel viewpoints~\cite{dyrad,rf4d,radarsplat,radarfields,huang2024dart}, including joint camera--radar rendering~\cite{carafe,radarsim}, but require scene-specific reconstruction. Existing generative methods synthesize radar point clouds conditioned on other sensor modalities: RadarGen~\cite{radargen} uses camera-derived depth, semantics, and optical flow, while 4D-RaDiff~\cite{radiff} uses LiDAR and bounding boxes. Alkanat et al.~\cite{alkanat2024automotive} estimate the density of radar points from camera images. We jointly generate camera and radar video from scene geometry and motion, without requiring camera or LiDAR inputs.

\paragraph{Controllable driving scene generation.}
Generating sensor observations from explicit scene controls enables annotated data synthesis and targeted evaluation of driving scenarios. Camera generation methods control scene content through road maps, object layouts, and camera poses~\cite{magicdrive,panacea, wang2024drivedreamer, Guo_2026_CVPR}, with video models incorporating scene dynamics and temporal consistency~\cite{magicdrivev2,instadrive, gao2024vista, wu2024drivescape}, including scene editing~\cite{wang2026horizonforge}. Beyond cameras, Cosmos-Drive-Dreams~\cite{cosmosdrivedreams} supports controllable camera and LiDAR synthesis, while occupancy-based methods generate both camera and LiDAR from shared scene layouts~\cite{uniscene}. We bring radar into this setting, jointly generating camera and radar sequences under shared geometry and motion controls.

\begin{figure*}[t]
  \centering
  \includegraphics[width=\linewidth]{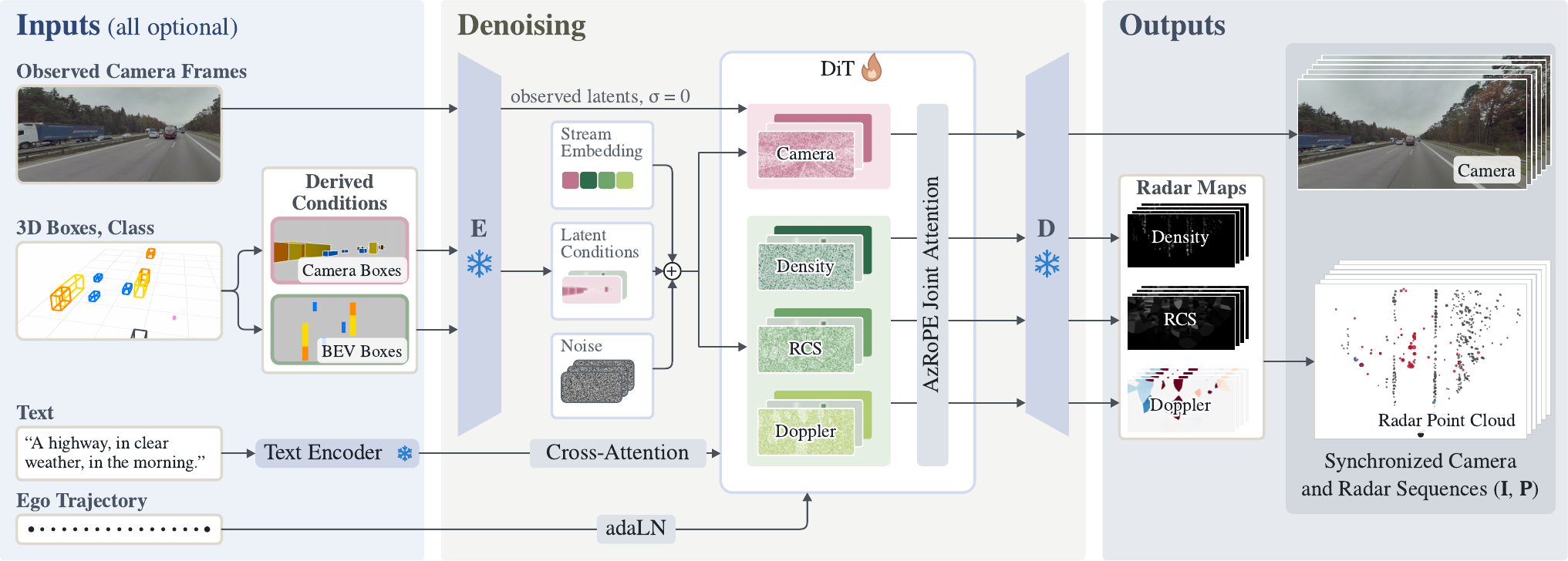}
  \caption{\textbf{Overview of \ours.} One diffusion transformer (DiT) jointly generates camera video and radar. \textbf{Inputs} (all optional): observed camera frames, 3D boxes, text, and ego trajectory. \textbf{Denoising}: the boxes are rendered as camera boxes and BEV boxes, and the frozen encoder E maps them and the observed frames to latents. Each stream (camera, density, RCS, Doppler) concatenates its noise, its latent conditions (camera or BEV boxes) and a stream identifier. Observed frames stay clean ($\sigma=0$). The DiT denoises all streams with our \georope{} joint attention, and receives the text through cross-attention and the ego trajectory through adaLN. \textbf{Outputs}: the decoder D gives the camera video and the radar maps, from which the radar point cloud is recovered, yielding synchronized camera and radar sequences.}
  \label{fig:overview}
\end{figure*}

\paragraph{Joint multimodal sensor generation.}
Joint sensor generation enables information exchange between complementary modalities to support consistent synthesis. Camera--LiDAR methods connect modalities through cross-modal feature exchange~\cite{holodrive}, epipolar-guided conditioning~\cite{xie2025x}, shared scene representations~\cite{uniscene,genesis}, or joint diffusion over aligned latents~\cite{unidrivedreamer}. 
Other methods synthesize camera and LiDAR from observed video \cite{wang2026sensor2sensor}, while related diffusion models support joint RGB--depth generation \cite{byung2025jointdit} and flexible image and geometry conditioning \cite{le2025one}.
Positional encodings can also connect views and modalities, by encoding each image patch with its 3D camera ray \cite{xie2026urope, griffiths2026rore, wu2026rayrope}.
Our design similarly couples camera and radar generation through an azimuth-aligned rotary embedding (\georope{}) and shared scene conditioning. Both modalities can exchange information while remaining grounded in explicit geometry and motion, without requiring either as an input. 
\section{Preliminaries}
\label{sec:prelim}

\paragraph{Radar measurements.}
Driving datasets provide radar as sparse point clouds of CFAR
detections~\cite{rohling1983cfar}.
Each point has a position, a radar cross section (RCS) measuring how
strongly it reflects, and a Doppler velocity, its radial velocity
relative to the sensor.
Range is resolved finely, but angular resolution is limited by the
antenna aperture, and elevation is coarse or not measured at
all, so radar is commonly
represented in BEV~\cite{radarpillars,rcbevdet,radargen}.
The \emph{unambiguous velocity interval} is the range of radial velocities a sensor can distinguish uniquely. Sensors extend this interval through additional processing, but failures can shift reported velocities by integer multiples of the original interval's width~\cite{roldan2024radelft}.

\paragraph{Radar as images.}
Generative models for images and video are trained on web-scale data, but radar has no comparably large pretrained generative model. Public radar datasets are small and differ widely in sensor and format, so training one from scratch is challenging.
RadarGen~\cite{radargen} bridges this gap by bringing radar to the image domain, so a pretrained image generative model and its autoencoder can be reused.
It represents each radar frame as three BEV maps: density, RCS, and Doppler.
The density map places a small Gaussian at each point, and the RCS and Doppler maps give each pixel the value of its nearest point.
These maps are dense and image-like, so a pretrained image VAE can encode them into latents and the generative model can operate there as usual.
After generation, point locations are recovered from the density map by sparse deconvolution, and their RCS and Doppler are read from the other two maps.

\paragraph{Video flow matching.}
We build on SANA-Video~\cite{sanavideo}, a pretrained text-to-video model.
Its Wan2.1 VAE~\cite{wan2025wan} encodes video into latents, and a diffusion transformer (DiT)~\cite{peebles2023scalable} with SANA's linear attention generates them from noise.
Each token carries its frame, row, and column as rotary position embeddings (RoPE)~\cite{roformer}.
The model is trained with flow matching~\cite{lipman2023flow,esser2024scaling}: a clean latent $\mathbf{x}_0$ is mixed with Gaussian noise $\boldsymbol{\epsilon}$ at level $\sigma$ as $\mathbf{x}_\sigma=(1-\sigma)\mathbf{x}_0+\sigma\boldsymbol{\epsilon}$, and the DiT learns to predict the velocity $\boldsymbol{\epsilon}-\mathbf{x}_0$.

\section{\ours{}}
\label{sec:method}

\paragraph{Problem formulation.}
Given scene conditions $\mathcal{C}$, \ours{} generates synchronized
RGB and radar sequences $\mathbf{I}$ and $\mathbf{P}$, respectively.
The RGB sequence is $\mathbf{I}\in\mathbb{R}^{T\times H\times W\times 3}$,
while the radar sequence is $\mathbf{P}=\{\mathbf{P}_t\}_{t=1}^T$,
where $\mathbf{P}_t\in\mathbb{R}^{N_t\times 4}$ contains $N_t$
radar points with BEV position, RCS, and Doppler velocity.
The conditions $\mathcal{C}$ can include any combination of
3D object boxes with classes over time, ego trajectory, text, and camera frames
(\cref{fig:overview}).
We model the conditional distribution
$p_\theta(\mathbf{I},\mathbf{P}\mid\mathcal{C},\Pi)$,
where $\Pi$ denotes the sensor calibration, including camera
intrinsics and the camera and radar poses on the vehicle.

\subsection{Joint camera and radar generation}
\label{sec:joint}

Following RadarGen, we keep only radar points inside the
camera's field of view and represent each radar frame as three
BEV maps (\cref{sec:prelim}), giving four synchronized streams:
RGB, density, RCS, and Doppler.
We encode all streams with SANA-Video's frozen VAE
and generate their latents together with a single DiT.
To adapt SANA-Video for joint generation, we concatenate
each stream's noisy latent along the channels with its
corresponding box-conditioning latent (described below) and a one-hot
stream identifier.
We divide the resulting representation into $2\times 2$
spatial patches per frame and project each patch into a token.
The DiT's linear attention operates across all streams and frames,
while its convolutional feed-forward layers stay within each
stream's spatiotemporal grid, so convolutions never mix modalities.
All four streams reuse the pretrained DiT output head
and VAE decoder.

\paragraph{Conditions.}
\textit{3D bounding boxes.} We condition generation on 3D object boxes by rendering them as images in both the camera view and BEV using the sensor
calibration $\Pi$.
Each box is colored by its object class.
In the camera view, colors are additionally shaded by range,
providing distance information that the 2D projection
would otherwise lack.
Both renderings are encoded using the frozen VAE, producing
box-conditioning latents aligned with their respective
modalities. 
The camera stream receives the camera-view box latents,
while all three radar streams receive the BEV box latents.
When boxes are not provided, their conditioning latents are
set to zero, with a presence flag distinguishing missing
conditioning from an empty scene.

\textit{Ego trajectory.}
Each frame's pose, relative to the first frame, is
embedded by a small network and added to the timestep
embedding, conditioning the DiT through adaptive layer
normalization (adaLN).
Missing poses are likewise set to zero with a presence flag.

\textit{Text.}
Scene captions describe the scene type, weather, time of day,
and lighting.
They are encoded with a frozen text encoder and provided
through cross-attention, as in SANA-Video.
When text is absent, we use the null caption.

\textit{Observed camera frames.}
When camera frames are given as conditioning, ranging from
the first image to the full video, they are encoded using the
same frozen VAE as the generated RGB sequence.
Their clean latents are held fixed at noise level zero and receive
no loss, while the remaining frames are generated from noise.

\subsection{Doppler representation}
\label{sec:doppler}

\begin{figure}[t]
  \centering
  \includegraphics[width=\columnwidth]{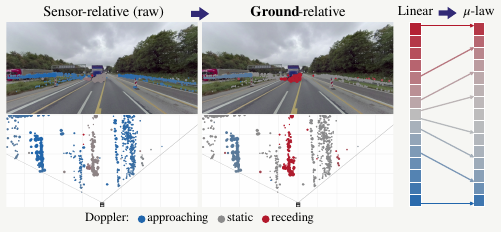}
  \caption{\textbf{Doppler representation.} Our representation removes ego-motion effects and emphasizes the low speeds that dominate radar returns. \textbf{Left:} The same radar frame in camera view (top) and BEV (bottom). Converting sensor-relative to ground-relative Doppler brings static returns to zero (gray), making object motion easier to distinguish. \textbf{Right:} $\mu$-law expands low speeds and compresses high speeds, allocating more of the encoded range to small velocity differences near zero. These choices improve generated Doppler fidelity, as shown in \cref{tab:ablation}.}
  \label{fig:doppler}
\end{figure}

Measured Doppler is challenging to model directly.
It depends on ego motion, and some returns have a velocity that is
off by a whole interval, where the sensor's disambiguation fails 
(\cref{sec:prelim}).
We therefore represent Doppler with a representation that is easier to learn (\cref{fig:doppler}).

We compensate for ego motion by adding the sensor's
velocity projected along each
point's line of sight.
The result is each point's radial velocity relative to the ground,
so static objects read zero.
When annotations are given, we use them to shift points off by a
whole interval back to their expected velocity.
The resulting velocities cluster around zero, where the frozen VAE
preserves them poorly, so we apply $\mu$-law coding, which gives
small velocities more precision (details of both steps in the supp.).
We invert this operation after recovering radar points
from the generated BEV maps.
At evaluation, we convert the generated Doppler back to the sensor
frame and compare it to the unmodified measurements.
We ablate both the ground-relative target and the $\mu$-law coding
in \cref{sec:ablations}.

\subsection{Azimuth-aligned rotary embedding}
\label{sec:georope}

Camera tokens lie on a perspective image grid and radar tokens
on a metric BEV grid, so their RoPE positions do not encode where
the two modalities correspond.
Both sensors, however, observe the same azimuth.

\begin{figure}[t]
  \centering
  \includegraphics[width=\linewidth]{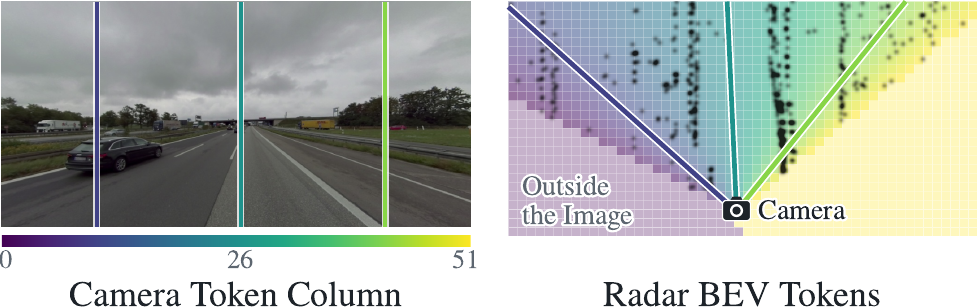}
  \caption{\textbf{\georope{}.} We align radar and camera tokens through shared horizontal RoPE coordinates (matching colors). Each radar BEV token is assigned the camera token column onto which its ground-plane center projects. Projections outside the image continue beyond its edges, up to a fixed range. \georope{} improves hit rate without boxes and speeds convergence with boxes (\cref{sec:ablations}).}
  \label{fig:georope}
\end{figure}

We therefore align their horizontal RoPE positions by mapping camera
image columns onto the radar BEV grid.
Using the sensor calibration, we project each radar token's
ground-plane center into the camera image and assign the
corresponding camera column as its horizontal RoPE position
(\cref{fig:georope}). 
For radar tokens outside the camera's field of view,
the projected column positions extend beyond the image
boundaries and are clipped to a fixed range.
All streams share frame positions.
As its vertical position, each radar token takes its BEV row,
placed below the camera rows.
The three radar maps share these positions and are distinguished
by the one-hot stream identifier, while the camera tokens retain
their original positional embeddings.
We evaluate the impact of \georope{} in \cref{sec:ablations}.

\subsection{Training and sampling}
\label{sec:train}

\paragraph{Training.}
We train all generated streams with the flow matching objective
(\cref{sec:prelim}), averaging the loss within each stream and then
across streams, so the camera and each radar map weigh equally.
All generated streams within a clip share the same noise level
$\sigma$.
To support flexible conditioning, each clip is trained in
one of two modes: joint RGB--radar generation, or
camera-to-radar generation, where the full camera video is
provided as conditioning.
In addition, we randomly drop individual conditioning
inputs during training.

\paragraph{Sampling.}
At inference, an Euler solver goes from noise to clean latents with classifier-free guidance~\cite{ho2022cfg} on the text against a negative prompt.
The VAE decodes the RGB video and the radar maps, and radar points are recovered as in \cref{sec:prelim}. Impl.\ details/runtimes are in supp.\ \cref{sec:implementation}.

\section{Experiments}

\begin{table*}
\centering
\includegraphics[width=\textwidth]{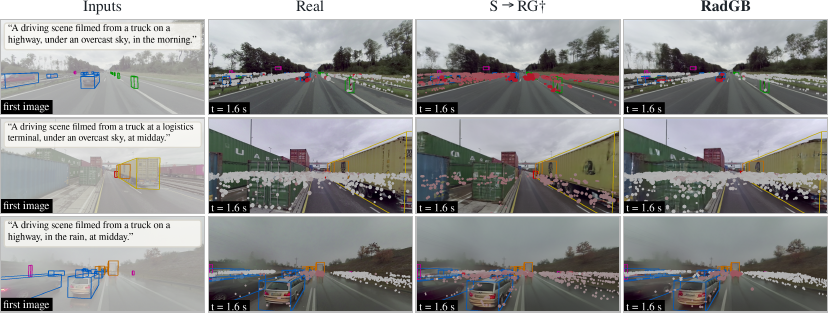}
\captionof{figure}{\textbf{Qualitative results for joint generation.} \ours{} jointly generates consistent camera and radar, with more realistic radar structure and Doppler than the strongest baseline. From left to right: inputs (first image, 3D boxes, ego trajectory, and text), real data, the strongest baseline (a video-to-radar cascade: S$\rightarrow$RG$^\dagger$), and \ours{}. Each comparison panel shows a camera frame at $t=1.6$ s with input boxes colored by class and radar overlaid on the ground plane. Radar points are colored by Doppler (blue $-20$, gray $0$, red $+20$ m/s), sized by RCS, and limited to the evaluated region (50 m, camera field of view). Videos are on the \projectpage.}
\vspace{-2mm}
\label{fig:joint}

\vspace{2mm}
\captionof{table}{\textbf{Joint camera--radar generation.} \ours{} improves every radar metric over video-to-radar cascade baselines. S: SANA-Video with our conditions; RG: RadarGen; RG$^\dagger$: RadarGen also given boxes and text. Static, Moving, Temporal: differences from real radar. Without input images, the background is unspecified, so CD-Loc, IoU, and F1 are only indicative. Full results in the supp.\ (\cref{tab:radar_full,tab:other_full}).}
\label{tab:joint}
\begingroup
\small
\setlength{\tabcolsep}{2.5pt}
\renewcommand{\arraystretch}{0.95}
\begin{tabular}{@{}lcccccccccccc@{}}
\toprule
 & \multicolumn{3}{c}{Radar fidelity} & \multicolumn{2}{c}{Object fidelity} & \multicolumn{2}{c}{MMD} & \multicolumn{3}{c}{Radar consistency} & \multicolumn{2}{c}{Camera} \\
\cmidrule(lr){2-4}\cmidrule(lr){5-6}\cmidrule(lr){7-8}\cmidrule(lr){9-11}\cmidrule(lr){12-13}
Method & CD-Loc$\downarrow$ & IoU@1m$\uparrow$ & F1$\uparrow$ & Hit rate$\uparrow$ & Density sim.$\uparrow$ & RCS$\downarrow$ & Doppler$\downarrow$ & Static$\downarrow$ & Moving$\downarrow$ & Temporal$\downarrow$ & FID$\downarrow$ & FVD$\downarrow$ \\
\midrule
\multicolumn{13}{@{}l}{\emph{First image given, bold indicates best}} \\
S $\rightarrow$ RG & 1.730 & 0.316 & 0.177 & 0.681 & 0.501 & 0.233 & 1.257 & 0.590 & 0.505 & 0.857 & \textbf{11.1} & \textbf{122.8} \\
S $\rightarrow$ RG$^\dagger$ & 1.656 & 0.329 & 0.175 & 0.872 & 0.594 & 0.174 & 1.338 & 0.604 & 0.515 & 0.815 & \textbf{11.1} & \textbf{122.8} \\
Ours & \textbf{1.378} & \textbf{0.405} & \textbf{0.341} & \textbf{0.932} & \textbf{0.639} & \textbf{0.091} & \textbf{0.179} & \textbf{0.089} & \textbf{0.126} & \textbf{0.129} & 11.4 & 131.8 \\
\midrule
\multicolumn{13}{@{}l}{\emph{No images given, bold indicates best}} \\
S $\rightarrow$ RG & 2.247 & 0.229 & 0.117 & 0.650 & 0.483 & 0.291 & 1.440 & 0.621 & 0.514 & 0.882 & 33.3 & 385.1 \\
S $\rightarrow$ RG$^\dagger$ & 2.121 & 0.246 & 0.122 & 0.865 & 0.586 & 0.253 & 1.433 & 0.619 & 0.525 & 0.838 & 33.3 & 385.1 \\
Ours & \textbf{2.112} & \textbf{0.282} & \textbf{0.227} & \textbf{0.924} & \textbf{0.628} & \textbf{0.242} & \textbf{0.259} & \textbf{0.077} & \textbf{0.197} & \textbf{0.127} & \textbf{25.5} & \textbf{282.7} \\
\bottomrule
\end{tabular}
\endgroup

\end{table*}

\paragraph{Datasets.}
We use MAN TruckScenes~\cite{fent2024man} as our main dataset.
It is recorded across diverse weather and lighting conditions.
We use the front-left camera and the radar returns within its field of view, up to 50\,m, for both training and evaluation.
Clips contain 17 frames at 10\,Hz.
We train on 5,749 clips from 523 scenes.
We evaluate on all 825 clips from 75 scenes.
As a second dataset, we use nuScenes~\cite{caesar2020nuscenes}, with a different vehicle and radar, recorded in city traffic (supp.\ \cref{sec:nuscenes}).
All results in this section are on MAN TruckScenes unless stated otherwise.

\paragraph{Baselines.}
For camera-to-radar generation, we compare against
RadarGen~\cite{radargen}.
Joint generation has, to our knowledge, no direct baseline, so we
construct a video-to-radar \textit{cascade}:
a video model generates RGB frames, and
RadarGen predicts radar for each frame.
For fairness, we fine-tune SANA-Video~\cite{sanavideo} (S)
on our dataset with all conditions used by \ours{}.
We also fine-tune RadarGen, trained on the same dataset with four
cameras, to our single-camera setting (RG), and a variant that
also accepts text and boxes (RG$^\dagger$).
We denote cascades by $A\!\rightarrow\!B$: video model $A$
generates the frames, radar model $B$ the radar.

We train \ours{} for 80k updates. The baselines are fine-tuned from their public weights and evaluated at their best validation step (10k updates for S, 3.75k for RG and RG$^\dagger$).

\subsection{Evaluation metrics}

\begin{table}[t]
\centering
\caption{\textbf{Downstream detection}: frozen detectors trained on real data, mAP as \% of Real (mean of three seeds). Real $=100$ is 0.484 radar (R), 0.285 camera (C), 0.558 fusion (F) and 0.290 detection agreement (A). Camera-to-radar uses the real camera. Gray: original RadarGen with four cameras. Bold: closest to Real.}
\label{tab:detection}
\small
\setlength{\tabcolsep}{2.6pt}
\begin{tabular}{@{}l@{\hspace{1pt}}*{8}{>{\centering\arraybackslash}p{1.15em}}@{}}
\toprule
\emph{Joint} & \multicolumn{4}{c}{First image given} & \multicolumn{4}{c}{No images given} \\
\cmidrule(lr){2-5}\cmidrule(l){6-9}
 & R & C & F & A & R & C & F & A \\
\midrule
S$\rightarrow$RG & 11 & 67 & 18 & 38 & 6 & 31 & 9 & 18 \\
S$\rightarrow$RG$^\dagger$ & 32 & 67 & 40 & 43 & 26 & 31 & 29 & 21 \\
Ours & \textbf{76} & \textbf{71} & \textbf{74} & \textbf{68} & \textbf{71} & \textbf{46} & \textbf{65} & \textbf{41} \\
\midrule
\emph{Camera-to-radar} & \multicolumn{4}{c}{Video, boxes and text} & \multicolumn{4}{c}{Full video given} \\
\cmidrule(lr){2-5}\cmidrule(l){6-9}
\textcolor{gray}{RG (4 cameras)} &  &  &  &  & \textcolor{gray}{26} & -- & \textcolor{gray}{34} & \textcolor{gray}{63} \\
RG$^\dagger$\,/\,RG & 34 & -- & 49 & 54 & \textbf{14} & -- & \textbf{24} & \textbf{37} \\
Ours & \textbf{75} & -- & \textbf{80} & \textbf{85} & 8 & -- & 15 & 22 \\
\bottomrule
\end{tabular}
\end{table}

\paragraph{Generation metrics.}

We follow RadarGen~\cite{radargen} and add radar consistency and
camera quality:
\begin{itemize}[leftmargin=1.2em, topsep=2pt,
                itemsep=1pt, parsep=0pt]
    \item \textbf{Radar fidelity.}
    CD-Loc measures point-location Chamfer distance;
    IoU@1m measures overlap; F1 additionally
    requires matching RCS and Doppler.

    \item \textbf{Object fidelity.}
    Hit rate measures the fraction of annotated objects
    receiving generated points; Density similarity compares
    their point counts with real radar.

    \item \textbf{Distribution similarity.}
    Maximum mean discrepancy (MMD)~\cite{gretton2012kernel} compares the RCS and
    Doppler distributions of generated and real points.

    \item \textbf{Radar consistency.}
    Static and Moving compare Doppler with ego and object
    motion; Temporal measures frame-to-frame consistency.

    \item \textbf{Camera quality.}
    We report FID~\cite{fid} and FVD~\cite{fvd}.
\end{itemize}
Full definitions are in supp.\ \cref{sec:metrics}.

\paragraph{Detection.} We evaluate generated data using radar-only, camera-only, and camera--radar fusion BEVFusion~\cite{bevfusion} detectors trained on real data. We report 3D detection mAP for cars, trucks, and trailers. Detection agreement (A) measures cross-modal consistency by treating each modality's detections as ground truth for the other and averaging the resulting mAPs. We normalize each metric by its value on real data (100\% = parity).

\subsection{Generation results}
\begin{table*}[t]
\centering
\captionof{table}{\textbf{Camera-to-radar generation from real video.} \ours{} improves all metrics when boxes and text accompany the video; with video alone, it improves radar fidelity and consistency, despite the baseline having depth and semantics from pretrained models. Gray: original four-camera RadarGen~\cite{radargen}. Full results in the supp.\ (\cref{tab:radar_full,tab:other_full}). Bold: best in each setting, excluding the gray reference.}
\label{tab:cam2radar}
\small
\setlength{\tabcolsep}{4pt}
\begin{tabular}{@{}lcccccccccc@{}}
\toprule
 & \multicolumn{3}{c}{Radar fidelity} & \multicolumn{2}{c}{Object fidelity} & \multicolumn{2}{c}{MMD} & \multicolumn{3}{c}{Radar consistency} \\
\cmidrule(lr){2-4}\cmidrule(lr){5-6}\cmidrule(lr){7-8}\cmidrule(lr){9-11}
Method & CD-Loc$\downarrow$ & IoU@1m$\uparrow$ & F1$\uparrow$ & Hit rate$\uparrow$ & Density sim.$\uparrow$ & RCS$\downarrow$ & Doppler$\downarrow$ & Static$\downarrow$ & Moving$\downarrow$ & Temporal$\downarrow$ \\
\midrule
\multicolumn{11}{@{}l}{\emph{Video, boxes and text given}} \\
RG$^\dagger$ & 1.575 & 0.346 & 0.185 & 0.884 & 0.595 & 0.164 & 1.284 & 0.603 & 0.519 & 0.796 \\
Ours & \textbf{1.384} & \textbf{0.405} & \textbf{0.341} & \textbf{0.932} & \textbf{0.636} & \textbf{0.088} & \textbf{0.186} & \textbf{0.089} & \textbf{0.126} & \textbf{0.130} \\
\midrule
\multicolumn{11}{@{}l}{\emph{Full video given}} \\
\textcolor{gray}{RG (4 cameras)} & \textcolor{gray}{1.482} & \textcolor{gray}{0.370} & \textcolor{gray}{0.234} & \textcolor{gray}{0.761} & \textcolor{gray}{0.552} & \textcolor{gray}{0.140} & \textcolor{gray}{0.956} & \textcolor{gray}{0.537} & \textcolor{gray}{0.542} & \textcolor{gray}{0.565} \\
RG & 1.618 & 0.336 & 0.192 & \textbf{0.724} & \textbf{0.520} & 0.217 & 1.183 & 0.588 & 0.515 & 0.831 \\
Ours & \textbf{1.557} & \textbf{0.351} & \textbf{0.303} & 0.604 & 0.474 & \textbf{0.090} & \textbf{0.205} & \textbf{0.041} & \textbf{0.276} & \textbf{0.115} \\
\bottomrule
\end{tabular}
\end{table*}

\paragraph{Joint generation.}
We evaluate two settings. Both use 3D boxes, ego trajectory, and text, with or without the first image.
\textit{First image given:} \ours{} improves every radar metric in \cref{tab:joint} over the cascades (examples in \cref{fig:joint}). Notably, F1 nearly doubles (0.341 vs.\ 0.177) and is higher in every scene. Boxes and text alone do not explain this gain. They help RadarGen place objects (hit rate 0.681 to 0.872), but leave its Doppler and temporal errors unchanged, while ours are 7$\times$ and 6$\times$ lower. These gains result from generating radar as a video rather than frame by frame, and from our Doppler representation (\cref{tab:ablation}). Detectors trained on real data reflect this: on our data, the radar and fusion detectors reach 76\% and 74\% of their real-data mAP, against 32\% and 40\% for the strongest cascade (\cref{tab:detection}). Joint generation costs little camera quality (FVD 131.8 vs.\ 122.8).

\textit{No images given:} Without the first image, the model never sees the static scene, such as the road and buildings, so its radar background cannot match the recorded one, and point-to-point metrics (CD-Loc, IoU, F1) are only indicative. The objects, however, are kept: hit rate 0.924 vs.\ 0.932, radar detection 71\% vs.\ 76\% of real, and unchanged Static and Temporal errors. The boxes and ego trajectory thus carry the objects and ego motion, while the image adds the background, which shows its value as a condition for radar. \ours{} still outperforms the cascades, with 5.5$\times$ lower Doppler MMD, a better camera (FVD 282.7 vs.\ 385.1), and fusion detection at 65\% of real against 29\%.
A paired bootstrap over the 75 validation scenes shows \ours{} better in 21 of 24 comparisons (supp.\ \cref{sec:ci}).
On nuScenes, \ours{} again improves every radar metric except density similarity, with Doppler MMD 0.658 vs.\ 4.061 for the best cascade, and a frozen radar detector keeps 72\% of its real-data mAP on our radar vs.\ 33\% (supp.\ \cref{sec:nuscenes}).

\paragraph{Camera-to-radar generation.}
\textit{Video, boxes, and text (vs.\ RG$^\dagger$):}  \ours{} improves every radar metric in \cref{tab:cam2radar} over RG$^\dagger$, with radar and fusion detection at 75\% and 80\% of real, against 34\% and 49\% (\cref{tab:detection}). RadarGen generates each frame separately, and, as a result, even from real video its temporal error is 6$\times$ ours.

\textit{Full video given (vs.\ RG):} \ours{} matches real points better than RG (F1 0.303 vs.\ 0.192, higher in every scene), but finds fewer objects (hit rate 0.604 vs.\ 0.724), and its radar detection is 8\% of real, against 14\%. Its F1 gain comes from the background and from realistic Doppler and RCS, while on objects RG is closer to real (in-box Chamfer 0.850 vs.\ 0.917, supp.\ \cref{tab:foreground}). This mirrors the no-image setting: the camera gives the background and the boxes give the objects. Without boxes, \ours{} must infer object distance from the images, a setting rare in its training, while RadarGen receives depth and semantics from pretrained models. Four-camera RadarGen scores higher still (hit rate 0.761, detection 26\%), likely due to its wider view.

\subsection{Poor visibility}

We additionally score good and poor visibility (dark, twilight, or glare) scenes separately and, since they differ, compare methods within each condition, relative to real data.

\begin{figure}[t]
  \centering
  \includegraphics[width=\linewidth]{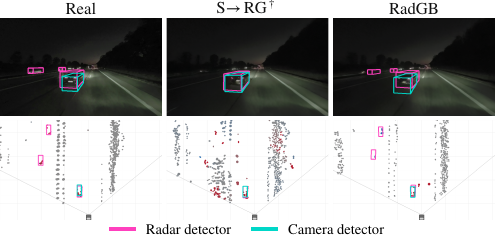}
  \caption{\textbf{Poor visibility.} \ours{} preserves radar detections of objects missed by the camera detector at night, whereas the cascade baseline loses these detections. Boxes show predictions from frozen \textcolor[HTML]{FF40BE}{radar} and \textcolor[HTML]{00D7C8}{camera} detectors trained on real data and applied to both real and generated scenes. The camera detector finds only the nearest car in all three columns. On S$\rightarrow$RG$^\dagger$, the radar detector also finds only this car, with a box matching the camera's. On \ours{}, as on real data, it also finds the two farther objects.}
  \label{fig:visibility}
  \vspace{-2mm}
\end{figure}

\textit{Joint generation:} Both models generate equally dark videos, but the cascade derives its radar from them and loses the objects its camera loses, falling from 36\% to 24\% of real radar detection. Our radar takes its objects from the boxes and, like real radar, still finds objects the camera misses, staying at 77\% of real in both splits (\cref{fig:visibility}). Fusion detection follows: ours goes from 76\% to 70\% of real, the cascade from 45\% to 29\% (supp.\ \cref{tab:visibility}).

 \textit{Camera-to-radar:} With video, boxes and text, our radar detection stays at 75\% of real, while RG$^\dagger$ drops from 39\% to 27\%. RG$^\dagger$ still places points on the boxes, but they become less accurate and less consistent over time. With video only, our objects come from the image, and our detection drops like RG's (10\% to 5\% vs.\ 18\% to 10\%). In every setting, our temporal consistency is unaffected, while RG's degrades, likely because it builds each frame from depth, segmentation and optical flow estimated on that dark frame.

\subsection{Applications}

\begin{figure}[t]
  \centering
  \includegraphics[width=0.93\columnwidth]{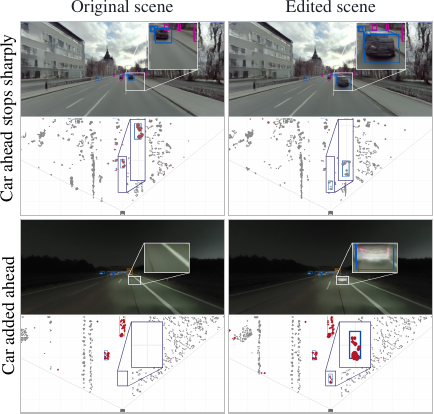}
  \caption{\textbf{Scene editing.} \ours{} translates box edits into consistent changes in camera and radar. Original and edited scenes use recorded and edited boxes, respectively, with the same seed and text and no image condition. \textbf{Top:} Stopping the car ahead changes its radar returns from moving (red) to static (gray); \textbf{Bottom:} adding a moving car introduces red returns inside its box. Insets magnify the edited regions. Each scene shows the generated camera frame with boxes above and radar in BEV below, colored as in \cref{fig:joint}. Videos and examples are on the \projectpage.}
  \label{fig:edit}
\end{figure}

\paragraph{Scene editing.} \ours{} can edit an existing scene by changing its conditions and regenerating it (\cref{fig:edit} and videos on the \projectpage). To test whether an edit is realistic, we run a camera--radar fusion detector trained on real data on 150 edited validation clips. An added car is detected in 59\% of its boxes, against 1\% in the same scene without the edit. A braking car is detected at its new position in 80\%, against 1\%. A deleted car is no longer detected (0\% after removal vs.\ 69\% before), while untouched cars are unaffected (72\% vs.\ 74\%). Results for all edits are in supp.\ \cref{sec:edit_eval}.

\paragraph{Improving perception with generated data.} A main use of a generator is to supply training data when real data is scarce. To test this, we edit the layouts of half of the validation drives, which the generator never saw, and generate new scenes from them without camera input. We train detectors on 10\% of the real training drives, with or without the generated scenes, and test on the other validation half. Generated data raises mAP from 26.4 to 30.9\% for radar, from 7.0 to 8.6\% for camera and from 28.3 to 31.9\% for fusion (supp.\ \cref{sec:supp_perception}). Thus, \ours{} can train detectors on controllable scenes that were never recorded, and its scenes are realistic enough to improve detection on real data.

\subsection{Ablations}
\label{sec:ablations}
\begin{table}[t]
\centering
\caption{\textbf{Ablations.} We ablate key design choices (at 60k updates, versus 80k for the main model in \cref{tab:joint}). \textcolor{abworse}{Red}: worse than Ours in the same setting, or than pretrained initialization for radar-only generation. *: the gap to Ours grows in poor visibility. Full results and visibility splits are in supp.\ \cref{tab:ablation_full,tab:ablation_vis}.}
\label{tab:ablation}
\small
\setlength{\tabcolsep}{3.5pt}
\begin{tabular}{@{}lcccc@{}}
\toprule
Method & CD-Loc$\downarrow$ & F1$\uparrow$ & Hit rate$\uparrow$ & Doppler MMD$\downarrow$ \\
\midrule
\multicolumn{5}{@{}l}{\emph{Joint generation, first image given}} \\
Ours & 1.420 & 0.333 & 0.928 & 0.162 \\
w/o \georope{} & \textcolor{abworse}{1.421} & \textcolor{abworse}{0.332} & 0.935 & 0.155 \\
Raw Doppler & \textcolor{abworse}{1.429} & \textcolor{abworse}{0.307} & 0.934 & \textcolor{abworse}{0.455} \\
w/o $\mu$-law & 1.393 & 0.337 & 0.934 & \textcolor{abworse}{0.331} \\
Ours as cascade & \textcolor{abworse}{1.456*} & \textcolor{abworse}{0.326*} & \textcolor{abworse}{0.926} & \textcolor{abworse}{0.164} \\
\midrule
\multicolumn{5}{@{}l}{\emph{Camera to radar, full video given}} \\
Ours & 1.586 & 0.301 & 0.614 & 0.184 \\
w/o \georope{} & \textcolor{abworse}{1.606} & \textcolor{abworse}{0.298} & \textcolor{abworse}{0.567*} & 0.181 \\
Raw Doppler & \textcolor{abworse}{1.600} & \textcolor{abworse}{0.268} & \textcolor{abworse}{0.610} & \textcolor{abworse}{0.485} \\
w/o $\mu$-law & 1.562 & 0.302 & 0.619 & \textcolor{abworse}{0.362} \\
\midrule
\multicolumn{5}{@{}l}{\emph{Radar only, from boxes, ego trajectory and text}} \\
Pretrained init & 2.017 & 0.225 & 0.918 & 0.218 \\
Random init & 2.004 & \textcolor{abworse}{0.179} & 0.918 & \textcolor{abworse}{0.450} \\
\bottomrule
\end{tabular}
\end{table}

We ablate our design choices in \cref{tab:ablation}. All models there, including Ours, are trained for 60k updates. 

\paragraph{AzRoPE.} We find that AzRoPE is most helpful when box conditioning is unavailable. When boxes are given, their camera-view and BEV projections anchor both modalities to the same object layout. This anchoring may explain why removing \georope{} changes radar metrics by less than 0.01. Without boxes, \georope{} raises the hit rate from 0.567 to 0.614, and from 0.542 to 0.610 in poor visibility specifically. In addition, even when box conditioning is provided, AzRoPE speeds up convergence: at 20k updates, CD-Loc is 1.668 with AzRoPE and 1.745 without (1.485 vs.\ 1.557 at 40k), and the two meet by 60k (see supp.).

\paragraph{Doppler representation.} Our Doppler representation mainly improves Doppler. Using raw Doppler nearly triples the Doppler MMD (0.455 vs.\ 0.162) and lowers F1. Without $\mu$-law, geometry is slightly better (CD-Loc 1.393 vs.\ 1.420), but the Doppler MMD doubles (0.331). Since spatial fidelity changes little, these results suggest that the representation primarily addresses the difficulty of modeling Doppler, rather than improving point placement.

\paragraph{Joint generation vs. cascading.} To isolate the role of joint generation from our other design choices, we also run \ours{} as a cascade: it first generates the video, and then generates the radar from that video. In good visibility, the two are close (CD-Loc 1.422 vs.\ 1.404, F1 0.338 vs.\ 0.342), since the generated video shows the scene clearly and the radar can follow it. In poor visibility, the cascade falls behind (CD-Loc 1.521 vs.\ 1.449, F1 0.304 vs.\ 0.317; \cref{tab:ablation_vis}). Joint generation denoises both sensors together, so the radar is not tied to a fixed, uninformative video.

\paragraph{Pretrained video prior.} To test whether a pretrained video model is a useful prior for radar, we train a radar-only variant: the same architecture as \ours{} with the camera stream removed, which generates only the three radar maps from the boxes, ego trajectory, and text. We train it twice, once from SANA-Video's released weights and once with random initialization. Starting from the pretrained weights halves the Doppler MMD and raises radar detection mAP from 53\% to 64\% of real (\cref{tab:ablation} and supp.\ \cref{tab:prior}). Since this variant never sees or generates camera images, this suggests that motion priors from video pretraining transfer to radar, even though the video model never saw radar.
\section{Conclusion}
\label{sec:conclusion}
We presented \ours{}, to our knowledge the first generative model of joint camera and radar sequences, directly from a scene description.
Its radar does not depend on the camera alone, so in poor visibility, pretrained detectors lose no more accuracy on our data than on real data, but drop sharply on the baselines.
A pretrained video model proves a strong starting point for radar, and together with a ground-relative Doppler representation, it yields radar with a fraction of the Doppler and temporal errors of camera-to-radar generation.
Generated scenes improve detector training on limited real data, and edits to the scene description take effect in both sensors, a step toward training and testing radar perception on safety-critical events specified directly.

\paragraph{Limitations and future work.}
\ours{} generates a single camera video and the radar within its field of view, in BEV without the measured elevation, up to 50\,m.
Given the camera alone, without boxes, it finds fewer objects than RadarGen, which uses pretrained depth and semantics.
Distilling such priors on good-visibility scenes may close this gap.
Natural extensions include multiple cameras, longer clips for closed-loop simulation, and radar with elevation.
Since video pretraining transferred to radar, the same prior could also generate other sensors with little paired data.

\iftoggle{cvprfinal}{%
\section*{Acknowledgments}
Or Litany acknowledges support from the Israel Science Foundation (grant 624/25) and the Azrieli Foundation Early Career Faculty Fellowship. The authors gratefully acknowledge this support. This research was supported by the Council for Higher Education in Israel under the Moonshot Project. This material is also based in part upon TK’s work supported by the Air Force Office of Scientific Research under award number FA9550-23-F-0014 in the amount of \$129,600. TK was also supported by the Draper Scholars Program at The Charles Stark Draper Laboratory, Inc.
}{}

{
    \small
    \bibliographystyle{ieeenat_fullname}
    \bibliography{main}
}

\clearpage
\setcounter{page}{1}
\maketitlesupplementary
\makeatletter
\setlength\@fptop{0pt}
\setlength\@dblfptop{0pt}
\makeatother
\renewcommand\floatpagefraction{.8}
\renewcommand\dblfloatpagefraction{.8}
\renewcommand{\topfraction}{.9}\renewcommand{\bottomfraction}{.8}\renewcommand{\textfraction}{.1}\renewcommand{\dbltopfraction}{.9}
\setcounter{topnumber}{3}\setcounter{bottomnumber}{2}\setcounter{totalnumber}{5}\setcounter{dbltopnumber}{2}
\setcounter{dblbotnumber}{3}  %
\setcounter{section}{0}
\renewcommand{\thesection}{\Alph{section}}
\renewcommand{\theHsection}{supp.\Alph{section}}

\addtocontents{toc}{\protect\contentsline {section}{SUPPSTART}{}{}}
\newif\ifinsupp
\insuppfalse
\begingroup
\makeatletter
\let\clearpage\relax
\renewcommand{\contentsname}{}
\setcounter{tocdepth}{2}
\let\oldcontentsline\contentsline
\renewcommand{\contentsline}[4]{%
  \def\temp{#2}%
  \def\marker{SUPPSTART}%
  \ifx\temp\marker
    \insupptrue
  \else
    \ifinsupp
      \oldcontentsline{#1}{#2}{#3}{#4}%
    \fi
  \fi
}%
\vspace{0.5em}
\noindent{\large\bfseries Contents}
\vspace{-1.5em}
\renewcommand*\l@section[2]{%
  \ifnum \c@tocdepth >\z@
    \addpenalty\@secpenalty
    \addvspace{0.3em \@plus\p@}%
    \setlength\@tempdima{1.5em}%
    \begingroup
      \parindent \z@
      \rightskip \@pnumwidth
      \parfillskip -\@pnumwidth
      \leavevmode \bfseries
      \advance\leftskip\@tempdima
      \hskip -\leftskip
      #1\nobreak\hfil
      \nobreak\hb@xt@\@pnumwidth{\hss #2}\par
    \endgroup
  \fi
}
\tableofcontents
\makeatother
\endgroup

\noindent\textbf{Please also see} the \projectpage{} for videos of the results.

\section{Implementation details}
\label{sec:implementation}

Our main experiments use MAN TruckScenes~\cite{fent2024man}, and this section describes that setup. We also evaluate on a second dataset, nuScenes. It uses the same model and recipe and differs only in the data, captions, Doppler and baseline checkpoints (\cref{sec:nuscenes}).

\subsection{Architecture}

\paragraph{Backbone and encoders.}
We initialize from SANA-Video 2B at 480p and fine-tune all denoiser weights. The backbone contains 20 blocks with hidden dimension 2240 and 20 attention heads. We use the frozen Gemma-2 2B-it text encoder with a maximum sequence length of 300 tokens. The frozen Wan2.1 VAE encodes all output streams and spatial conditions into 16-channel latents, with spatial compression of $8\times$ and temporal compression of $4\times$. We use posterior means rather than sampled latents.

\paragraph{Stream inputs.}
The encoded box conditions are concatenated with the noisy latents, their presence flags, and a one-hot stream identifier before the shared input projection. The ego-pose MLP receives $(x,y,\sin\psi,\cos\psi)$, with $x$ and $y$ divided by 50\,m, for the poses associated with each latent frame, together with a presence flag. The weights for additional input channels and the final layer of the ego-pose MLP are zero-initialized.

\paragraph{\georope{}.}
The backbone's RoPE has 20 temporal, 18 height and 18 width frequency pairs. \georope{} sets the width position of each radar token, used by all 18 width frequencies. This position is the camera token column of the token's BEV cell center, from a pinhole projection with each clip's calibration. Columns are fractional and limited to 15\% of the image width beyond each edge, from $-8.3$ to $59.3$ for the 52 image columns. Cells far outside the view, or behind the camera, therefore share an edge value.

\subsection{Data and representation}

\paragraph{Data.}
We use the front-left camera of MAN TruckScenes, with 5,749 training clips and 825 validation clips. Each clip contains 17 frames at 10\,Hz, spanning 1.6 seconds and producing five latent frames. Camera images are resized to $400\times832$ and padded to $480\times832$, with 32 pixels above and 48 below.

\paragraph{Captions.}
Captions are built from the TruckScenes scene tags with a fixed template: area, weather, time of day and, when tagged, twilight, dark or sun glare. For example, ``A driving scene filmed from a truck on a highway, in clear weather, at midday.'' The training and validation clips have 50 distinct captions.

\paragraph{Radar maps.}
Radar maps use an $832\times832$ BEV grid covering $100\times100$\,m, with approximately 0.12\,m cells. We retain the forward half, covering $50\times100$\,m, and pad its $416\times832$ maps with 32 pixels above and below. All four streams therefore have spatial latent resolution $60\times104$. Only radar points within the camera frustum are retained. RCS is encoded over $[-20,66]$\,dBsm. Each radar map is replicated across the three VAE input channels and encoded separately.

\paragraph{Ground-relative Doppler.}
TruckScenes stores each point's Doppler relative to the moving radar. We make Doppler ground-relative by adding the velocity of the point's radar, projected on its line of sight. Each radar's velocity comes from the ego poses at the frame timestamps.
The radar measures Doppler within an unambiguous interval of about 50\,m/s and resolves the ambiguity on the sensor. TruckScenes does not store this correction, and some returns, mostly fast ones, are off by a whole interval. In the training targets only, we shift a point by this interval when the shift brings it to its annotated box's radial velocity, or to zero for a static return. This changes about 1\% of the points.
For evaluation, we convert generated Doppler back to the sensor frame. Generated points carry no radar identity, so we use the velocity of the nearest radar mount. We compare the result with the unmodified measurements.

\paragraph{Doppler $\mu$-law coding.}
We code ground-relative Doppler over $[-60,60]$\,m/s with $\mu$-law, $\mu=20$. To choose the coding, we encode and decode the Doppler maps of 40 validation clips with the frozen VAE and compare the decoded velocity with the true one at every occupied cell (\cref{tab:mulaw}). Most cells are static, and $\mu$-law reduces their error from 0.30 to 0.06\,m/s. Fast cells (1\%) get worse. Between $\mu=10$ and 50 the overall error changes little. $\mu$-law helps less on sensor-relative Doppler, whose static returns are not at zero. The two steps are complementary. With linear coding, ground-relative Doppler alone barely changes the error (0.348 vs.\ 0.341\,m/s), and $\mu$-law alone reaches at best 0.198. Together they reach 0.146.

\begin{table}\centering
\caption{\textbf{Doppler coding through the frozen VAE.} Doppler maps of 40 validation clips are encoded and decoded. Mean absolute error of the decoded velocity (m/s) at the 350k occupied cells, by true ground-relative speed (share of cells in brackets), and share of cells within 0.5\,m/s. $\mu=0$ is linear coding. Ours: ground-relative, $\mu=20$.}
\label{tab:mulaw}
\small
\setlength{\tabcolsep}{3pt}
\begin{tabular}{@{}lcccccc@{}}
\toprule
 & $<$1\,m/s & 1--5 & 5--30 & $\geq$30 & All & Error $\leq$0.5\,m/s \\
$\mu$ & (91\%) & (3\%) & (4\%) & (1\%) & & (\%) \\
\midrule
\multicolumn{7}{@{}l}{\emph{Ground-relative}} \\
0   & 0.303 & 0.386 & 0.898 & 1.71 & 0.348 & 92.2 \\
5   & 0.121 & 0.204 & 0.934 & 2.41 & 0.186 & 97.8 \\
10  & 0.087 & 0.175 & 1.008 & 2.73 & 0.161 & 97.8 \\
20 (Ours) & 0.061 & 0.158 & 1.112 & 3.07 & 0.146 & 97.7 \\
50  & 0.040 & 0.150 & 1.270 & 3.51 & 0.138 & 97.5 \\
100 & 0.031 & 0.155 & 1.394 & 3.85 & 0.140 & 97.3 \\
\midrule
\multicolumn{7}{@{}l}{\emph{Sensor-relative}} \\
0   & 0.293 & 0.364 & 0.891 & 2.00 & 0.341 & 89.0 \\
5   & 0.150 & 0.230 & 0.926 & 2.13 & 0.209 & 97.2 \\
10  & 0.133 & 0.219 & 0.986 & 2.28 & 0.198 & 97.2 \\
20  & 0.131 & 0.223 & 1.067 & 2.47 & 0.202 & 96.9 \\
50  & 0.152 & 0.254 & 1.199 & 2.80 & 0.232 & 95.1 \\
100 & 0.185 & 0.295 & 1.309 & 3.07 & 0.271 & 90.7 \\
\bottomrule
\end{tabular}
\end{table}

\subsection{Training}

\paragraph{Condition dropout and generation modes.}
We independently drop box renders, ego trajectory, and text with probability 0.1 per clip. Camera-view and BEV box renders are dropped together. We train joint generation on 85\% of clips and camera-to-radar generation on 15\%. In joint generation, the first camera image is independently dropped with probability 0.15. In camera-to-radar generation, the full camera video remains clean and is excluded from the loss. Although only 15\% of clips train camera-to-radar generation, \ours{} outperforms RG$^\dagger$, which is fine-tuned for this task alone, on every metric of \cref{tab:cam2radar} (F1 0.341 vs.\ 0.185). One model serves all four generation settings.

\paragraph{Flow matching and loss.}
We draw $u$ from a logit-normal distribution with underlying normal mean 0 and standard deviation 1, and use $\lfloor1000u\rfloor$ to index the SANA training schedule with flow shift 3. All generated streams share this draw. Given camera content and padding bands remain clean and receive no loss. We average the MSE over supervised cells and channels within each stream, then equally over supervised streams: four in joint generation and three in camera-to-radar generation.

\paragraph{Optimization.}
We train for 80,000 updates on eight NVIDIA H200 GPUs, using one clip per GPU and two gradient-accumulation steps for an effective batch size of 16. We use AdamW with learning rate $10^{-4}$, $\beta=(0.9,0.999)$, $\epsilon=10^{-10}$, and no weight decay. The learning rate warms up linearly over 1,000 updates, remains constant until update 56,000, and decays linearly to zero thereafter. The ablation models use the same recipe for 60,000 updates, with the decay starting at update 42,000. We use bfloat16 autocasting and clip the gradient norm at 0.1.

\subsection{Sampling and point recovery}
\label{sec:sampling}

\paragraph{Sampling.}
We use 50 Euler steps with flow shift 8 and text guidance scale 6.
Both guidance branches, with and without text, retain all supplied non-text conditions, and given camera latents remain fixed throughout sampling. We use SANA-Video's default negative prompt and seed each clip with $42$ plus its index. We do not guide on the boxes (\cref{sec:box_guidance}).

\paragraph{Point-cloud recovery.}
Following RadarGen~\cite{radargen}, we recover point locations by sparse deconvolution of the density map using iteratively reweighted $\ell_1$ minimization (IRL1) with a FISTA solver. Spatial parameters are scaled from RadarGen's 512 grid to ours to preserve their extent in meters. We use a density-kernel standard deviation of 3.25 cells (approximately 0.39\,m) and an attribute-map fill distance of 83.2 cells (10\,m). Recovery uses an $\ell_1$ weight of 0.0018, five outer IRL1 iterations, 3,000 inner FISTA iterations, and a point threshold of 2.0, chosen to match real point counts after a VAE round trip on training clips. Each recovered point receives RCS and Doppler from its corresponding map cell, with inverse $\mu$-law decoding applied to Doppler.

\subsection{Runtime}
\label{sec:runtime}

\paragraph{Training time.} Training takes 3.3\,s per update. The 80k updates take 74\,h (about 590 GPU-hours), and each 60k ablation takes 55\,h.

\paragraph{Generation time.} On one NVIDIA H200, \ours{} takes about 150\,s per clip: 50\,s to sample and 98\,s to decode and recover the points. Sampling is slower than for S (16\,s) because the three radar streams add 23.4k tokens to the 7.8k of the camera video. Sampling time grows by 3.1$\times$ for 4.0$\times$ the tokens, as SANA's attention is linear in sequence length. The cascades take about 57\,s: 16\,s for the S video and 41\,s for RadarGen, including its depth, segmentation and flow models. Our additions to the backbone have 5M parameters, 0.25\% of its 2B. The gains over the cascades therefore do not come from added capacity.

\subsection{Baselines}
\label{sec:baselines}
S fine-tunes all weights of SANA-Video 2B on our training clips, with the camera conditions of \ours{}: first frame, caption, camera-view boxes and ego trajectory. It trains for 15k updates with the optimizer of \ours{} and samples as \ours{}. It is evaluated at its best validation step, 10k.
RG and RG$^\dagger$ fine-tune all weights of the public RadarGen with its own recipe, on the front-left camera only, for 4.4k updates, and are evaluated at 3.75k. RG$^\dagger$ adds a box map as a fourth condition, and the caption through RadarGen's text encoder. Both sample 20 steps per frame.

\section{Metric definitions}
\label{sec:metrics}
\paragraph{Evaluation set.}
Radar metrics use the 2,620 annotated keyframes of the 824 validation clips that have them. The 825th clip's only keyframe is its first frame, which is never scored.
Points and boxes are kept within $|x|,|y|<50$\,m and the camera's field of view.
Temporal consistency and camera quality use frames 1--16 of the same clips, excluding the conditioning first image.

\paragraph{Radar fidelity.}
CD-Loc, IoU@1m, F1, MMD, Hit rate and Density similarity follow RadarGen~\cite{radargen}.
CD-Loc is the Chamfer distance between generated and real point locations in BEV. CD-Full also includes RCS and Doppler.
IoU@1m counts a point as covered when the other cloud has a point within 1\,m, and combines the coverage of both clouds as an IoU.
F1 matches generated and real points one to one and counts a match when the two points are within 1\,m, 8\,dBsm in RCS, and 2.5\,m/s in Doppler. R and P are the recall and precision of this matching.
MMD compares the distributions of point locations (Loc), RCS and Doppler with a sum of five RBF kernels.
All are computed per keyframe and averaged.

\paragraph{Object fidelity.}
Hit rate is the share of annotated boxes with at least one real point in their BEV footprint that also contain at least one generated point.
Density similarity is the ratio of the smaller to the larger point count in each box, averaged over all boxes. A box empty in both clouds counts as 1, and a box empty in one as 0.

\paragraph{Radar consistency.}
Static is the share of points outside moving boxes whose Doppler is within 1\,m/s of the value predicted by ego motion.
Moving is the share of points inside boxes moving at 1\,m/s or more whose Doppler is within 2\,m/s of the value predicted by the box velocity. Boxes are enlarged by 0.5\,m.
Real radar also has inconsistent returns, so a model can exceed it. We therefore report the absolute difference from real radar.
Temporal consistency is the Chamfer distance between consecutive frames after aligning them with the ego poses. We report its absolute difference from the recorded clip.

\paragraph{Camera quality.}
FID~\cite{fid} and KID~\cite{kid} use Inception features of all generated frames. KID is reported $\times 10^3$.
FVD~\cite{fvd} uses I3D features of the 16 generated frames of each clip.

\paragraph{Detection.}
We train BEVFusion~\cite{bevfusion} radar-only, camera-only and fusion detectors on the real TruckScenes training keyframes, with the front-left camera and the radar in its field of view.
They detect cars, trucks and trailers within 50\,m.
AP averages center-distance thresholds of 0.5, 1, 2 and 4\,m, as in nuScenes~\cite{caesar2020nuscenes}, and mAP averages the three classes.
We train three seeds and average their mAP.
Detection agreement (A) treats the camera detector's detections as ground truth for the radar detector and vice versa, then averages the two mAPs. Agreement needs no annotations and tests whether the two generated sensors describe the same objects. \ours{} reaches 68\% of real agreement, against 43\% for the best cascade.
In camera-to-radar generation, the camera detector sees the real camera.
We report every detection value as a percentage of the same detector's score on real data.

\section{Results}
\label{sec:supp_results}
The tables and figures of this section are in \cref{sec:full_truckscenes}.

\subsection{All generation metrics}
\label{sec:full_results}
\noindent\textit{Supports \cref{tab:joint,tab:cam2radar}.}
All metrics of the camera-to-radar (\cref{tab:cam2radar}) and joint generation (\cref{tab:joint}) experiments: RadarGen's whole-scene metrics in \cref{tab:radar_full}, the remaining metrics in \cref{tab:other_full}, and RadarGen's foreground metrics in \cref{tab:foreground}.

\subsection{Qualitative results}
\label{sec:qualitative}
\begin{figure*}[!t]
  \centering
  \includegraphics[width=0.8\textwidth]{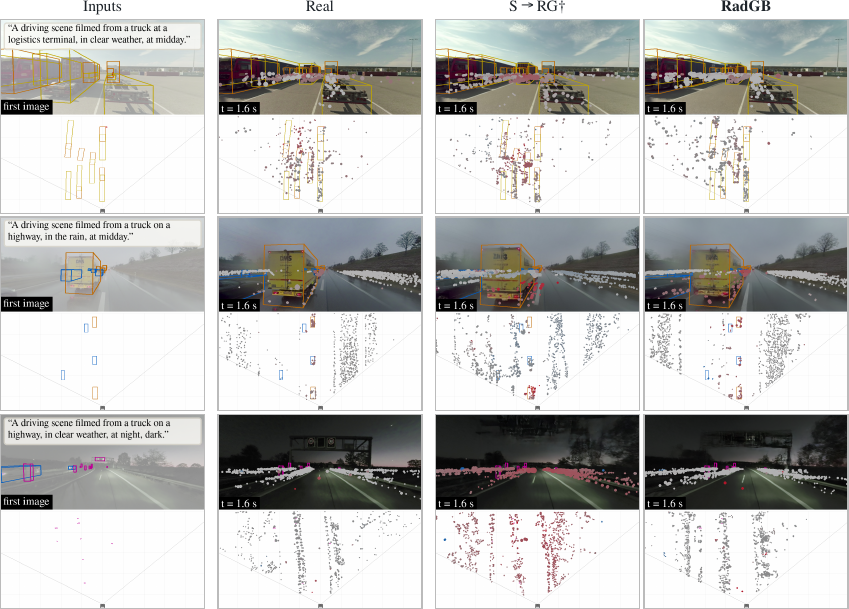}
  \caption{\textbf{Joint generation}, more examples as in \cref{fig:joint}, with the generated radar also in BEV below each camera frame, $t=1.6$\,s. Boxes are inputs and drawn in every panel. Doppler colors as in \cref{fig:joint}.}
  \label{fig:supp_joint}
  \vspace{3mm}
  \includegraphics[width=0.8\textwidth]{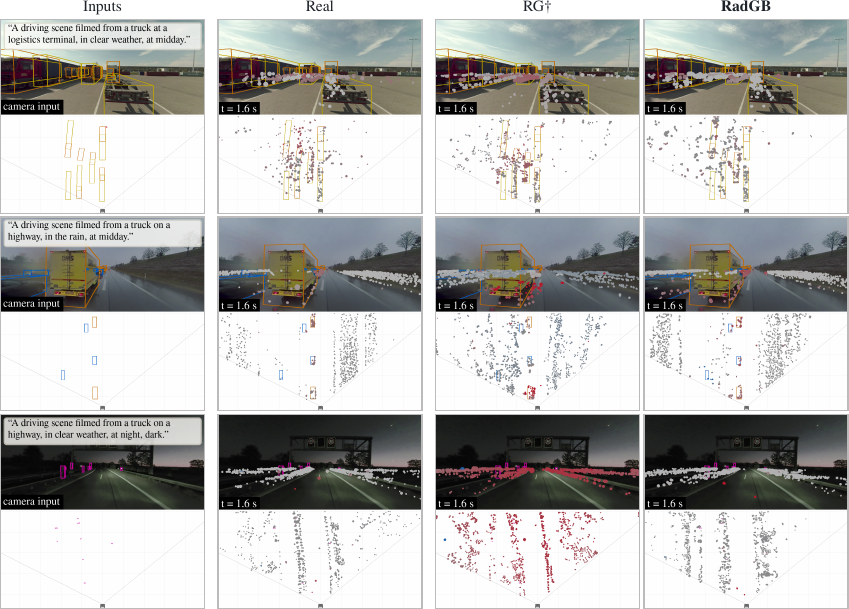}
  \caption{\textbf{Camera-to-radar generation} from the real camera video, boxes and text (the \emph{Video, boxes and text given} rows of \cref{tab:cam2radar}), $t=1.6$\,s. Generated radar on the real camera frame and in BEV. Boxes are inputs and drawn in every panel. Doppler colors as in \cref{fig:joint}.}
  \label{fig:supp_c2r}
\end{figure*}

\noindent\textit{Supports \cref{fig:joint}.}
\cref{fig:supp_joint} shows more joint generation examples, as in \cref{fig:joint}, with the radar also in BEV. \cref{fig:supp_c2r} shows camera-to-radar generation on the same scenes. Videos of joint generation, scene editing and camera-to-radar generation are on the \projectpage.

\subsection{Poor visibility}
\label{sec:poor_visibility}
\noindent\textit{Supports \cref{fig:visibility}.}
\cref{tab:visibility} scores good- and poor-visibility scenes separately, and \cref{tab:vis_det} gives the downstream detection. The split follows the lighting tag of each TruckScenes scene. Good visibility is the 49 validation scenes tagged as illuminated, with 538 scored clips. Poor visibility is the other 26 scenes, with 286 clips: 9 dark, 11 twilight, 5 glare, and 1 tagged as other lighting.
\ours{} keeps its radar quality in poor visibility. \ours{} is best in 39 of the 40 radar cells of \cref{tab:visibility}, across both splits and all four settings. In poor visibility, the Doppler MMD of \ours{} is 20$\times$ below the best cascade (0.068 vs.\ 1.350).

\section{Applications}
\label{sec:supp_applications}

\subsection{Scene editing}
\label{sec:edit_eval}
\noindent\textit{Supports \cref{fig:edit}.}
Each clip gets one edit of each applicable type (boxes or ego trajectory), generated without the first image and compared with the unedited sample of the same seed and caption (\cref{tab:edit_eval}). Edited vehicles, cars or trucks with their trailers, are called cars in \cref{tab:edit_eval}. A deleted vehicle is removed. A lane change moves a moving vehicle 3.5\,m sideways into an adjacent lane with traffic. An added vehicle copies a moving one, shifts it up to 8\,m along its path, and places it 3.5\,m into an adjacent lane. A braking vehicle decelerates at 8 to 9.8\,m/s$^2$ from the second frame. In the ego lane change, the truck moves 3.6\,m sideways over the clip, while all other boxes keep their positions. A box counts as detected at a keyframe when a vehicle detection above the detector's score threshold lies within 2\,m of it. Added and moved cars are found at their new position and almost never at the old one. No edit leaves a ghost. In all four rows where a car should vanish, radar and fusion detect at most 3\% of the old boxes, against 69--84\% before the edit. Moved cars are as detectable as untouched ones. Radar finds 73\% of lane-changed cars in their new lane, as for untouched cars (73\%). Fusion finds 80\% of braked cars at their braked spot, against 72\% of untouched cars. Braking cars start at highway speed, so only some stop within the 1.6\,s clip.

\begin{table}
\centering
\caption{\textbf{Scene editing, detection.} Percent of boxes with a vehicle detected within 2\,m, by detectors trained on real data, on 150 validation clips without the first image. Orig.: the same scene generated without the edit, with the same seed and caption. Edit: the edited scene.}
\label{tab:edit_eval}
\small
\setlength{\tabcolsep}{2.4pt}
\begin{tabular}{@{}l cc cc cc@{}}
\toprule
 & \multicolumn{2}{c}{Radar (R)} & \multicolumn{2}{c}{Camera (C)} & \multicolumn{2}{c}{Fusion (F)} \\
\cmidrule(lr){2-3}\cmidrule(lr){4-5}\cmidrule(lr){6-7}
 & orig. & edit & orig. & edit & orig. & edit \\
\midrule
\multicolumn{7}{@{}l}{\textit{Should appear}} \\
\quad Car added & 1 & 61 & 2 & 17 & 1 & 59 \\
\quad Car lane change, new lane & 0 & 73 & 2 & 29 & 0 & 67 \\
\quad Car brakes, braked spot & 2 & 68 & 15 & 41 & 1 & 80 \\
\midrule
\multicolumn{7}{@{}l}{\textit{Should vanish}} \\
\quad Car deleted & 76 & 0 & 39 & 0 & 69 & 0 \\
\quad Car lane change, old lane & 81 & 0 & 37 & 1 & 70 & 0 \\
\quad Car brakes, unbraked spot & 84 & 3 & 51 & 6 & 84 & 2 \\
\quad Ego lane change, old spots & 84 & 1 & 41 & 1 & 77 & 1 \\
\midrule
\multicolumn{7}{@{}l}{\textit{Should stay}} \\
\quad Ego lane change, new spots & 84 & 75 & 43 & 29 & 77 & 66 \\
\quad Untouched cars & 77 & 73 & 39 & 38 & 74 & 72 \\
\bottomrule
\end{tabular}
\end{table}

\subsection{Improving perception}
\label{sec:supp_perception}
\noindent\textit{Supports the perception results of the main paper.}
We split the validation scenes into two halves. From the 264 clips of one half, we generate 528 clips without camera input, two per clip, from edited layouts. Vehicles are shifted along their tracks, removed or inserted, and the lighting and weather caption is redrawn, among daytime settings only (e.g., morning or midday, clear or overcast). The edited boxes serve as labels. We train BEVFusion detectors for radar (from scratch), camera (from ImageNet-pretrained ResNet-50) and fusion (from ImageNet-pretrained ResNet-50) on 10\% of the training drives, with and without the generated clips, for the same number of updates. Real samples are drawn twice as often as generated ones. The camera and fusion detectors use our generated camera frames. We test on the other half of the validation scenes and average over two disjoint 10\% subsets with 8 seeds each (\cref{tab:synth_det_heldout}). The 95\% confidence interval combines a paired bootstrap over validation drives with the seed variance.
Generated data improves all three detectors in good visibility. In poor visibility the gains are smaller and not significant, likely because the redrawn captions describe daylight variations only. We also compare \ours{} with the SANA\(\to\)RadarGen cascade (S\(\to\)RG\(^\dagger\)) using the same edited layouts and conditions, with no image input. Training on \ours{}-generated data yields a 4.5-point radar mAP gain over the real-only baseline, compared with a 1.5-point gain for cascade-generated data.

\paragraph{Targeted interventions.} We also test whether \ours{} can generate data targeted to a detector’s failure cases, as shown in the ``+ targeted'' rows of \cref{tab:synth_det_heldout}. We identify objects missed by a real-only radar detector trained on 10\% of the training drives in at least 6 of 8 seeds for each of two training subsets (1,453 of 3,318 test-half objects). We summarize these objects by class, range, local density, scene type, time of day, and weather to form a failure profile. We then select layouts from the designated generation half of validation, choosing layouts that best match this profile. We apply the same editing operations as before, bias edits toward the failure classes and ranges, sample time of day and weather from the failure profile, and generate the same amount of training data with our model. Since we mine failures on the test half, this experiment is in-sample with respect to those failures: it measures whether targeted augmentation can address the identified misses, rather than whether it generalizes to unseen failures. Compared with augmentation using random layouts, which yields a 4.5-point radar mAP gain over the real-only baseline, targeted augmentation yields an 8.8-point gain.

\paragraph{Impact of generated data as real data grows.} We keep the generated set fixed and double the real training data from 10\% of the drives to 20\% and 40\%. The radar detector's gain from adding our data shrinks from 4.5 to 2.8 and 2.0 mAP, and the fusion detector's from 3.6 to 2.0 and 1.4. Generated data helps most when real data is scarce, though the generated data also makes up a smaller share of training at larger scales.

\begin{table}
\centering
\caption{\textbf{Detection with generated data.} BEVFusion detectors trained on 10\% of the TruckScenes training drives, without (\emph{Real}) and with generated scenes added (same number of updates). \emph{+ ours}: scenes our model generates from edited layouts of half of the validation scenes. \emph{+ cascade}: the same edited layouts, conditions, and amount of data, generated by the SANA$\to$RadarGen cascade baseline. \emph{+ targeted}$^\ddagger$: the same amount of data from our model, generated to match the conditions (classes, ranges, scene density, time of day, weather) of objects the \emph{Real} radar detector misses. Tested on the other half of the validation scenes, split by visibility. mAP$\times$100, averaged over two training subsets and 8 seeds each. Small numbers: gain over Real. Bold: the 95\% CI of the gain excludes zero. $^\ddagger$ Layouts come from the generation half, matched to the objects the Real detector misses on the test half.}
\label{tab:synth_det_heldout}
\small
\setlength{\tabcolsep}{3pt}
\begin{adjustbox}{max width=\columnwidth}
\begin{tabular}{@{}llccc@{}}
\toprule
Test split & Training data & Radar & Camera & Fusion \\
\midrule
\shortstack[l]{Good visibility\\(870 keyframes)} & Real & 29.1 & 10.0 & 31.1 \\
 & Real + cascade & 31.6\,{\scriptsize +2.5} & \textbf{11.9}\,{\scriptsize +1.9} & \textbf{34.2}\,{\scriptsize +3.1} \\
 & Real + ours & \textbf{35.0}\,{\scriptsize +5.9} & \textbf{12.4}\,{\scriptsize +2.4} & \textbf{36.1}\,{\scriptsize +5.0} \\
 & Real + targeted$^\ddagger$ & \textbf{38.9}\,{\scriptsize +9.8} & \textbf{14.3}\,{\scriptsize +4.2} & \textbf{41.8}\,{\scriptsize +10.8} \\
\midrule
\shortstack[l]{Poor visibility\\(455 keyframes)} & Real & 23.1 & 2.6 & 24.5 \\
 & Real + cascade & 22.0\,{\scriptsize $-$1.1} & 3.1\,{\scriptsize +0.4} & 24.5\,{\scriptsize +0.0} \\
 & Real + ours & 24.5\,{\scriptsize +1.4} & 2.9\,{\scriptsize +0.3} & 25.4\,{\scriptsize +0.9} \\
 & Real + targeted$^\ddagger$ & \textbf{28.3}\,{\scriptsize +5.2} & 3.5\,{\scriptsize +0.8} & 28.3\,{\scriptsize +3.8} \\
\midrule
\shortstack[l]{All\\(1,325 keyframes)} & Real & 26.4 & 7.0 & 28.3 \\
 & Real + cascade & 27.9\,{\scriptsize +1.5} & \textbf{8.4}\,{\scriptsize +1.4} & 30.5\,{\scriptsize +2.2} \\
 & Real + ours & \textbf{30.9}\,{\scriptsize +4.5} & \textbf{8.6}\,{\scriptsize +1.6} & \textbf{31.9}\,{\scriptsize +3.6} \\
 & Real + targeted$^\ddagger$ & \textbf{35.3}\,{\scriptsize +8.8} & \textbf{10.0}\,{\scriptsize +3.1} & \textbf{37.3}\,{\scriptsize +9.0} \\
\bottomrule
\end{tabular}%
\end{adjustbox}
\end{table}

\section{Ablations and analysis}
\label{sec:supp_ablations}

\subsection{Full ablations}
\label{sec:ablation_full}
\noindent\textit{Supports \cref{tab:ablation}.}
All metrics of the ablations (\cref{tab:ablation}) are in \cref{tab:ablation_full}, and under good and poor visibility in \cref{tab:ablation_vis}. For Ours as cascade, the 60k model first generates the camera video jointly, with the first image given. We encode this video with the VAE and generate the radar from it with the same model in camera-to-radar mode, with all other conditions given. Ours as cascade uses the same weights as Ours, so it isolates joint sampling. It is worse on 8 of the 10 metrics of \cref{tab:ablation_full}, and its CD-Loc gap to Ours grows fourfold in poor visibility (\cref{tab:ablation_vis}). Raw Doppler lowers F1 by 0.026 to 0.034 in all four splits of \cref{tab:ablation_vis}, while CD-Loc barely moves. Ground-relative coding is what makes static returns consistent. Raw Doppler triples the Static error in joint generation (0.284 vs.\ 0.089).

\subsection{Ablations over training}
\label{sec:convergence}
\begin{figure}
  \centering
  \includegraphics[width=\columnwidth]{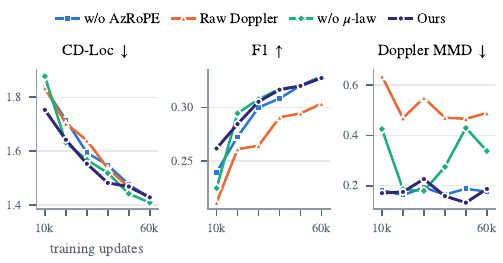}
  \caption{\textbf{Ablations over training.} Radar metrics of the ablations (\cref{tab:ablation}) every 10k updates, on 150 validation clips, joint generation with the first image given.}
  \label{fig:convergence}
\end{figure}

\noindent\textit{Supports the \georope{} convergence in \cref{sec:ablations}.}
\cref{fig:convergence} scores the ablations of \cref{tab:ablation} every 10k updates, on 150 validation clips, in joint generation with the first image given. CD-Loc and F1 improve with training for all variants. \georope{} speeds up convergence. Without it, CD-Loc is higher by 0.04 to 0.08 up to 40k (on the full validation set, 1.745 vs.\ 1.668 at 20k). The two meet by 50k on these clips (1.475 without vs.\ 1.468 with). They are equal on the full validation set at 60k (1.421 vs.\ 1.420, \cref{tab:ablation_full}). The $\mu$-law encoding keeps Doppler stable. Without it, Doppler MMD is close to ours at 20k and 30k and then stays higher, 0.430 at 50k and 0.338 at 60k. Ours stays between 0.13 and 0.23. Raw Doppler does not converge more slowly. It converges to a worse point. Its Doppler MMD stays above 0.46 after 20k, and its F1 is lower at every step.

\subsection{Pretrained video prior}
\label{sec:prior}
\begin{figure}
  \centering
  \includegraphics[width=\columnwidth]{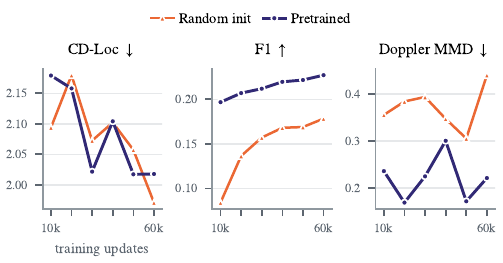}
  \caption{\textbf{Pretrained video prior over training.} Radar metrics of the two radar-only models (\cref{tab:prior}) every 10k updates, on 150 validation clips.}
  \label{fig:prior_conv}
\end{figure}

\noindent\textit{Supports the pretrained video prior in \cref{sec:ablations}.}
Both radar-only models (\cref{tab:prior}) generate returns on the same share of objects (hit rate 0.918, \cref{tab:prior}). However, the pretrained model halves the Doppler MMD, has much smaller consistency gaps (static 0.050 vs.\ 0.386), and reaches 64\% of real radar detection mAP, against 53\%. Our joint model, given no images, performs about the same as the pretrained radar-only model, with slightly higher radar detection (67\% vs.\ 64\% of real), so generating the camera does not cost radar quality.
\cref{fig:prior_conv} follows both models every 10k updates, on 150 validation clips. The pretrained model has a higher F1 and a lower Doppler MMD at every step, while CD-Loc is similar.

\makeatletter\begingroup\renewenvironment{table}[1][]{\par\noindent\begin{minipage}{\linewidth}\def\@captype{table}}{\end{minipage}\par\vspace{3mm}}%
\begin{table}
\centering
\caption{\textbf{Pretrained video prior.} Radar-only models (no camera input or output) generate radar from boxes, ego trajectory and caption, 60k updates each. RCS, Dop.: MMD. Det.: radar detection mAP as \% of Real. Static, Moving: difference from real radar. Bold: better of the two radar-only models. Gray: our joint model (pretrained init.) at 60k, no images given, for reference.}
\label{tab:prior}
\small
\setlength{\tabcolsep}{2.2pt}
\begin{adjustbox}{max width=\linewidth}
\begin{tabular}{@{}lcccccccc@{}}
\toprule
Init. & Hit$\uparrow$ & Dens.$\uparrow$ & RCS$\downarrow$ & Dop.$\downarrow$ & Static$\downarrow$ & Moving$\downarrow$ & Temp.$\downarrow$ & Det.$\uparrow$ \\
\midrule
\textcolor{gray}{Joint (Ours, 60k)} & \textcolor{gray}{0.913} & \textcolor{gray}{0.620} & \textcolor{gray}{0.268} & \textcolor{gray}{0.222} & \textcolor{gray}{0.072} & \textcolor{gray}{0.209} & \textcolor{gray}{0.133} & \textcolor{gray}{67} \\
\midrule
\multicolumn{9}{@{}l}{\emph{Radar only}} \\
Random & \textbf{0.918} & \textbf{0.613} & 0.318 & 0.450 & 0.386 & 0.441 & 0.204 & 53 \\
Pretrained & \textbf{0.918} & 0.610 & \textbf{0.267} & \textbf{0.218} & \textbf{0.050} & \textbf{0.196} & \textbf{0.155} & \textbf{64} \\
\bottomrule
\end{tabular}
\end{adjustbox}
\end{table}
\endgroup\makeatother
\subsection{Box guidance}
\label{sec:box_guidance}
\noindent\textit{Supports the sampling setup in \cref{sec:sampling}.}
Our sampler guides only on text. Box guidance adds $w\,(v - v_{\text{nobox}})$ to the guided velocity, where $v_{\text{nobox}}$ drops the boxes and keeps the caption, at the cost of one more network pass per step. \cref{tab:box_guidance} tests $w=1,2,3$ on 150 validation clips, in joint generation with the first image given. With $w=1$, radar detection gains 4.0 mAP points and fusion detection 5.0 in good visibility, with no significant change in radar fidelity. Larger weights give no further gain in good visibility and worsen CD-Loc and F1. All other results use $w=0$.

\makeatletter\begingroup\renewenvironment{table}[1][]{\par\noindent\begin{minipage}{\linewidth}\def\@captype{table}}{\end{minipage}\par\vspace{3mm}}%
\begin{table}[!htb]
\centering
\caption{\textbf{Box guidance.} Joint generation with the first image given, on 150 validation clips. $w=0$ is our sampler, and the other rows give the change from it. Radar and fusion mAP from the frozen detectors of \cref{tab:detection}, mean of three seeds. $^*$: the 95\% interval of a paired bootstrap over scenes excludes zero.}
\label{tab:box_guidance}
\small
\setlength{\tabcolsep}{2.4pt}
\begin{adjustbox}{max width=\linewidth}
\begin{tabular}{@{}lccccccc@{}}
\toprule
 & & & & \multicolumn{2}{c}{Good visibility} & \multicolumn{2}{c}{Poor visibility} \\
\cmidrule(lr){5-6}\cmidrule(l){7-8}
$w$ & CD-Loc$\downarrow$ & F1$\uparrow$ & Doppler$\downarrow$ & R mAP$\uparrow$ & F mAP$\uparrow$ & R mAP$\uparrow$ & F mAP$\uparrow$ \\
\midrule
0 & 1.430 & 0.328 & 0.164 & 0.361 & 0.401 & 0.229 & 0.235 \\
1 & $+$0.005 & $-$0.002 & $+$0.005 & $+$0.040$^*$ & $+$0.050$^*$ & $+$0.005 & $+$0.017$^*$ \\
2 & $+$0.018$^*$ & $-$0.007$^*$ & $+$0.005 & $+$0.031$^*$ & $+$0.046$^*$ & $+$0.006 & $+$0.025$^*$ \\
3 & $+$0.018$^*$ & $-$0.010$^*$ & $-$0.002 & $+$0.035$^*$ & $+$0.049$^*$ & $+$0.006 & $+$0.032$^*$ \\
\bottomrule
\end{tabular}
\end{adjustbox}
\end{table}
\endgroup\makeatother
\section{Confidence intervals}
\label{sec:supp_additional}
\label{sec:ci}
\cref{tab:ci} gives the difference between \ours{} and the best baseline, with 95\% intervals from a paired bootstrap over the 75 validation scenes. \ours{} is better in 21 of 24 comparisons, including Doppler MMD and F1 in every setting. The exceptions (see \cref{tab:joint,tab:cam2radar}) are CD-Loc and RCS with no images given, which are on par, and the hit rate with the full video given, where RG is higher.
\makeatletter\begingroup\renewenvironment{table*}[1][]{\begin{strip}\def\@captype{table}\centering}{\end{strip}}\begin{table*}[!b]
\centering
\caption{\textbf{Confidence intervals.} \ours{} minus the best baseline for each setting and metric, on the validation set. Brackets give 95\% intervals from a paired bootstrap over the 75 validation scenes. Values are scene-level estimates, so they can differ from \cref{tab:joint,tab:cam2radar} by up to 0.006.}
\label{tab:ci}
\small
\begin{tabular}{@{}lcccccc@{}}
\toprule
Setting & CD-Loc$\downarrow$ & IoU@1m$\uparrow$ & F1$\uparrow$ & Hit rate$\uparrow$ & RCS MMD$\downarrow$ & Doppler MMD$\downarrow$ \\
\midrule
\multicolumn{7}{@{}l}{\emph{Joint generation}} \\
First image given & $-$0.278 & $+$0.077 & $+$0.164 & $+$0.060 & $-$0.084 & $-$1.083 \\
 & {\scriptsize [$-$0.321,\,$-$0.236]} & {\scriptsize [$+$0.063,\,$+$0.092]} & {\scriptsize [$+$0.150,\,$+$0.179]} & {\scriptsize [$+$0.047,\,$+$0.072]} & {\scriptsize [$-$0.116,\,$-$0.055]} & {\scriptsize [$-$1.330,\,$-$0.845]} \\[2pt]
No images given & $-$0.009 & $+$0.036 & $+$0.106 & $+$0.059 & $-$0.010 & $-$1.180 \\
 & {\scriptsize [$-$0.108,\,$+$0.094]} & {\scriptsize [$+$0.024,\,$+$0.050]} & {\scriptsize [$+$0.093,\,$+$0.119]} & {\scriptsize [$+$0.045,\,$+$0.071]} & {\scriptsize [$-$0.060,\,$+$0.033]} & {\scriptsize [$-$1.502,\,$-$0.884]} \\[2pt]
\midrule
\multicolumn{7}{@{}l}{\emph{Camera-to-radar}} \\
Video, boxes and text given & $-$0.192 & $+$0.059 & $+$0.157 & $+$0.048 & $-$0.076 & $-$1.101 \\
 & {\scriptsize [$-$0.236,\,$-$0.150]} & {\scriptsize [$+$0.047,\,$+$0.073]} & {\scriptsize [$+$0.142,\,$+$0.171]} & {\scriptsize [$+$0.035,\,$+$0.060]} & {\scriptsize [$-$0.109,\,$-$0.047]} & {\scriptsize [$-$1.380,\,$-$0.841]} \\[2pt]
Full video given & $-$0.061 & $+$0.015 & $+$0.113 & $-$0.120 & $-$0.127 & $-$0.982 \\
 & {\scriptsize [$-$0.104,\,$-$0.021]} & {\scriptsize [$+$0.004,\,$+$0.026]} & {\scriptsize [$+$0.099,\,$+$0.126]} & {\scriptsize [$-$0.143,\,$-$0.097]} & {\scriptsize [$-$0.183,\,$-$0.080]} & {\scriptsize [$-$1.225,\,$-$0.756]} \\[2pt]
\bottomrule
\end{tabular}
\end{table*}
\endgroup\makeatother

\makeatletter\def\fps@table{!htbp}\def\fps@figure{!htbp}\makeatother
\setcounter{topnumber}{4}\setcounter{bottomnumber}{4}\setcounter{totalnumber}{8}\setcounter{dbltopnumber}{4}
\renewcommand{\topfraction}{.95}\renewcommand{\bottomfraction}{.95}\renewcommand{\textfraction}{0}
\renewcommand{\dbltopfraction}{.95}\renewcommand{\floatpagefraction}{.5}\renewcommand{\dblfloatpagefraction}{.5}

\section{nuScenes results}
\label{sec:nuscenes}
\begin{figure*}[!b]
  \centering
  \includegraphics[width=0.9\textwidth]{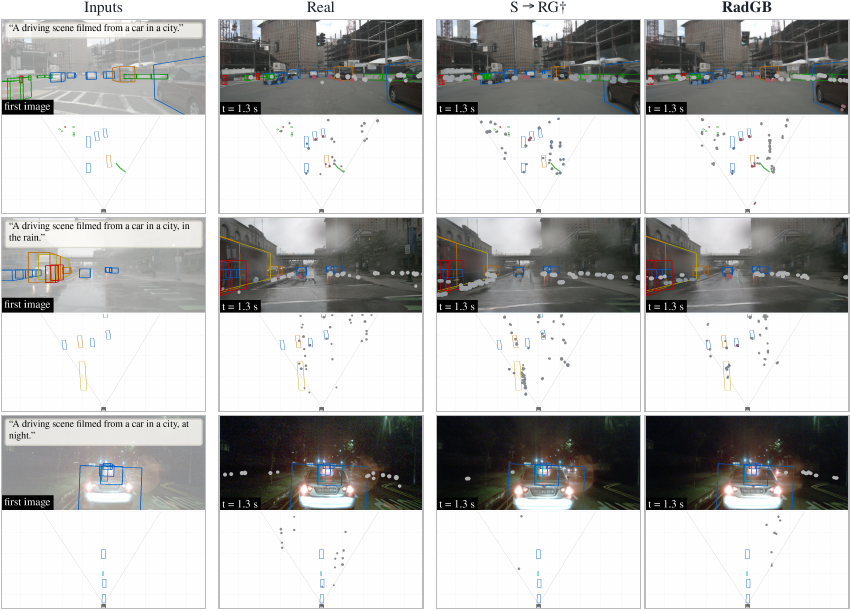}
  \caption{\textbf{Joint generation on nuScenes}, as in \cref{fig:supp_joint}, $t=1.3$\,s. Boxes are inputs and drawn in every panel. Doppler colors as in \cref{fig:joint}.}
  \label{fig:nus_joint}
\end{figure*}

To test generality beyond TruckScenes, we add a second dataset for evaluation, nuScenes~\cite{caesar2020nuscenes}. We use its front camera and the radar returns within its field of view, up to 50\,m, with 8,832 training clips, and evaluate on 1,735 validation clips. Clips contain 17 frames at the camera's 12\,Hz, spanning 1.3 seconds. Camera images are cropped to the same aspect ratio and resized to $400\times832$. Doppler is ground-relative, from the compensated velocities that nuScenes provides, and needs no interval correction. Captions use only the rain and night tags of the nuScenes scene descriptions. All other settings follow TruckScenes.
\ours{} trains from SANA-Video for 80k updates. The baselines are fine-tuned as on TruckScenes, with RG and RG$^\dagger$ starting from RadarGen's nuScenes weights, and evaluated at their best validation step (15k updates for S, 7k for RG and RG$^\dagger$).
As on TruckScenes, \ours{} improves every radar metric over the cascades in joint generation with the first image given, except density similarity. For example, CD-Loc 3.207 vs.\ 3.585 and Doppler MMD 0.658 vs.\ 4.061.
The gains carry over to a different vehicle, radar and setting, with cars in city traffic instead of trucks on highways.
With no images given, \ours{} again improves every radar metric except density similarity.
The largest gain is in Doppler. Static objects read zero Doppler in our radar, with a Static error of 0.002 vs.\ 0.797 for the best cascade, with the first image given.
Given the real video, boxes and text, \ours{} also outperforms RG$^\dagger$ on every radar metric except density similarity.
Downstream, a frozen radar detector keeps 72\% of its real-data mAP on our radar with the first image given, vs.\ 33\% on the best cascade (\cref{tab:supp_nus_det}).
The camera detector scores about the same on both (83\% vs.\ 82\%), so the gain comes from the radar.
\cref{tab:nus} gives the results, and \cref{fig:nus_joint} shows joint generation examples.

\newpage
\begin{table}[!t]\begingroup\renewenvironment{table}[1][]{}{}\begin{table}
\centering
\caption{\textbf{Downstream detection on nuScenes.} Frozen detectors trained on real nuScenes data, mAP as \% of Real (mean of three seeds). Real $=100$ is 0.074 radar (R), 0.223 camera (C), 0.313 fusion (F) and 0.062 detection agreement (A). Camera-to-radar uses the real camera. Gray: RadarGen's nuScenes checkpoint on the real video of all six cameras. Bold: closest to Real, excluding the gray row.}
\label{tab:supp_nus_det}
\small
\setlength{\tabcolsep}{2.6pt}
\begin{tabular}{@{}l@{\hspace{1pt}}*{8}{>{\centering\arraybackslash}p{1.15em}}@{}}
\toprule
\emph{Joint} & \multicolumn{4}{c}{First image given} & \multicolumn{4}{c}{No images given} \\
\cmidrule(lr){2-5}\cmidrule(l){6-9}
 & R & C & F & A & R & C & F & A \\
\midrule
S$\rightarrow$RG & 15 & 82 & 39 & 21 & 10 & 34 & 20 & 21 \\
S$\rightarrow$RG$^\dagger$ & 33 & 82 & 52 & 32 & 25 & 34 & 30 & 26 \\
Ours & \textbf{72} & \textbf{83} & \textbf{84} & \textbf{49} & \textbf{60} & \textbf{43} & \textbf{60} & \textbf{30} \\
\midrule
\emph{Camera-to-radar} & \multicolumn{4}{c}{Video, boxes and text given} & \multicolumn{4}{c}{Full video given} \\
\cmidrule(lr){2-5}\cmidrule(l){6-9}
\textcolor{gray}{RG (6 cameras)} &  &  &  &  & \textcolor{gray}{23} & -- & \textcolor{gray}{55} & \textcolor{gray}{29} \\
RG$^\dagger$\,/\,RG & 36 & -- & 63 & 35 & \textbf{18} & -- & \textbf{49} & \textbf{22} \\
Ours & \textbf{75} & -- & \textbf{92} & \textbf{57} & 11 & -- & 42 & 15 \\
\bottomrule
\end{tabular}
\end{table}
\endgroup\end{table}
\begin{table*}
\centering
\caption{\textbf{nuScenes results.} Same settings and metrics as \cref{tab:joint,tab:cam2radar}, on 1,735 validation clips. Ours: trained on nuScenes only. With no images given, the background is not specified, so radar fidelity (CD-Loc, IoU, F1) is only indicative. Bold: best in each setting, excluding the gray row. Gray: RadarGen's nuScenes checkpoint on the real video of all six cameras.}
\label{tab:nus}
\small
\setlength{\tabcolsep}{2.5pt}
\begin{tabular}{@{}lcccccccccccc@{}}
\toprule
& \multicolumn{3}{c}{Radar fidelity} & \multicolumn{2}{c}{Object fidelity} & \multicolumn{2}{c}{MMD} & \multicolumn{3}{c}{Radar consistency} & \multicolumn{2}{c}{Camera} \\
\cmidrule(lr){2-4}\cmidrule(lr){5-6}\cmidrule(lr){7-8}\cmidrule(lr){9-11}\cmidrule(lr){12-13}
Method & CD-Loc$\downarrow$ & IoU@1m$\uparrow$ & F1$\uparrow$ & Hit rate$\uparrow$ & Density sim.$\uparrow$ & RCS$\downarrow$ & Doppler$\downarrow$ & Static$\downarrow$ & Moving$\downarrow$ & Temporal$\downarrow$ & FID$\downarrow$ & FVD$\downarrow$ \\
\midrule
\multicolumn{13}{@{}l}{\textbf{Joint generation}} \\
\multicolumn{13}{@{}l}{\emph{First image given}} \\
S $\rightarrow$ RG & 3.867 & 0.086 & 0.026 & 0.398 & \textbf{0.626} & 0.619 & 4.197 & 0.816 & 0.697 & 2.335 & \textbf{7.5} & \textbf{64.1} \\
S $\rightarrow$ RG$^\dagger$ & 3.585 & 0.101 & 0.031 & 0.520 & 0.610 & 0.508 & 4.061 & 0.797 & 0.675 & 1.882 & \textbf{7.5} & \textbf{64.1} \\
Ours & \textbf{3.207} & \textbf{0.148} & \textbf{0.113} & \textbf{0.705} & 0.594 & \textbf{0.384} & \textbf{0.658} & \textbf{0.002} & \textbf{0.102} & \textbf{0.253} & 7.7 & 67.0 \\
\multicolumn{13}{@{}l}{\emph{No images given}} \\
S $\rightarrow$ RG & 5.051 & 0.046 & 0.014 & 0.343 & \textbf{0.624} & 0.708 & 4.305 & 0.839 & 0.743 & 2.466 & 28.4 & \textbf{165.9} \\
S $\rightarrow$ RG$^\dagger$ & 4.665 & 0.059 & 0.018 & 0.477 & 0.608 & 0.596 & 4.134 & 0.815 & 0.723 & 2.044 & 28.4 & \textbf{165.9} \\
Ours & \textbf{4.620} & \textbf{0.095} & \textbf{0.071} & \textbf{0.663} & 0.590 & \textbf{0.550} & \textbf{0.720} & \textbf{0.006} & \textbf{0.142} & \textbf{0.326} & \textbf{26.7} & 187.8 \\
\midrule
\multicolumn{13}{@{}l}{\textbf{Camera-to-radar}} \\
\multicolumn{13}{@{}l}{\emph{Video, boxes and text given}} \\
RG$^\dagger$ & 3.431 & 0.112 & 0.034 & 0.562 & \textbf{0.608} & 0.465 & 4.018 & 0.788 & 0.676 & 1.813 & & \\
Ours & \textbf{3.218} & \textbf{0.149} & \textbf{0.114} & \textbf{0.714} & 0.596 & \textbf{0.383} & \textbf{0.680} & \textbf{0.003} & \textbf{0.098} & \textbf{0.254} & & \\
\multicolumn{13}{@{}l}{\emph{Full video given}} \\
\textcolor{gray}{RG (6 cameras)} & \textcolor{gray}{3.270} & \textcolor{gray}{0.115} & \textcolor{gray}{0.063} & \textcolor{gray}{0.499} & \textcolor{gray}{0.646} & \textcolor{gray}{0.454} & \textcolor{gray}{3.272} & \textcolor{gray}{0.657} & \textcolor{gray}{0.604} & \textcolor{gray}{1.257} & & \\
RG & 3.678 & \textbf{0.098} & 0.029 & \textbf{0.446} & 0.627 & 0.568 & 4.247 & 0.820 & 0.704 & 2.250 & & \\
Ours & \textbf{3.654} & 0.095 & \textbf{0.074} & 0.395 & \textbf{0.641} & \textbf{0.409} & \textbf{0.718} & \textbf{0.043} & \textbf{0.321} & \textbf{0.276} & & \\
\bottomrule
\end{tabular}
\end{table*}

\FloatBarrier
\section{Full results on TruckScenes}
\label{sec:full_truckscenes}
Full results of the experiments in the main paper, discussed in \cref{sec:supp_results,sec:supp_ablations}.
\makeatletter\global\@colroom\@colht\global\vsize\@colht\makeatother  %
\makeatletter\begingroup\renewenvironment{table}[1][]{\par\noindent\begin{minipage}{\linewidth}\def\@captype{table}}{\end{minipage}\par}%
\begin{table}
\centering
\caption{\textbf{Downstream detection, good and poor visibility}: frozen detectors trained on real data, mAP as \% of Real (mean of three seeds), on the keyframes of \cref{tab:visibility}. Real $=100$ is 0.538\,/\,0.324 radar (R), 0.366\,/\,0.105 camera (C), 0.615\,/\,0.379 fusion (F) and 0.368\,/\,0.084 detection agreement (A), good\,/\,poor visibility. Camera-to-radar uses the real camera. Bold: closest to Real in each setting, excluding gray. Gray: the original RadarGen~\cite{radargen} with its four input cameras.}
\label{tab:vis_det}
\small
\setlength{\tabcolsep}{2.6pt}
\begin{tabular}{@{}l@{\hspace{1pt}}*{8}{>{\centering\arraybackslash}p{1.15em}}@{}}
\toprule
 & \multicolumn{4}{c}{Good visibility} & \multicolumn{4}{c}{Poor visibility} \\
\cmidrule(lr){2-5}\cmidrule(l){6-9}
 & R & C & F & A & R & C & F & A \\
\midrule
\multicolumn{9}{@{}l}{\emph{Joint}, \emph{first image given}} \\
S$\rightarrow$RG & 14 & 67 & 22 & 40 & 7 & 69 & 12 & 41 \\
S$\rightarrow$RG$^\dagger$ & 36 & 67 & 45 & 47 & 24 & 69 & 29 & 43 \\
Ours & \textbf{77} & \textbf{71} & \textbf{76} & \textbf{71} & \textbf{77} & \textbf{72} & \textbf{70} & \textbf{66} \\
\midrule
\multicolumn{9}{@{}l}{\emph{Joint}, \emph{no images given}} \\
S$\rightarrow$RG & 7 & 28 & 10 & 18 & 6 & \textbf{61} & 10 & 39 \\
S$\rightarrow$RG$^\dagger$ & 29 & 28 & 32 & 22 & 22 & \textbf{61} & 27 & 37 \\
Ours & \textbf{72} & \textbf{46} & \textbf{66} & \textbf{43} & \textbf{73} & 57 & \textbf{64} & \textbf{57} \\
\midrule
\multicolumn{9}{@{}l}{\emph{Camera-to-radar}, \emph{video, boxes and text given}} \\
RG$^\dagger$ & 39 & -- & 55 & 56 & 27 & -- & 34 & 61 \\
Ours & \textbf{76} & -- & \textbf{82} & \textbf{86} & \textbf{75} & -- & \textbf{74} & \textbf{94} \\
\midrule
\multicolumn{9}{@{}l}{\emph{Camera-to-radar}, \emph{full video given}} \\
\textcolor{gray}{RG (4 cameras)} & \textcolor{gray}{33} & -- & \textcolor{gray}{42} & \textcolor{gray}{65} & \textcolor{gray}{13} & -- & \textcolor{gray}{18} & \textcolor{gray}{50} \\
RG & \textbf{18} & -- & \textbf{30} & \textbf{39} & \textbf{10} & -- & \textbf{16} & \textbf{44} \\
Ours & 10 & -- & 19 & 24 & 5 & -- & 9 & 25 \\
\bottomrule
\end{tabular}
\end{table}
\endgroup\makeatother

\newcommand{\stacktables}[2]{\begin{table*}[!t]\begin{adjustbox}{max totalheight=0.95\textheight,center}\begin{minipage}{\textwidth}\begingroup\renewenvironment{table*}[1][]{}{}%
  \input{tables/#1}\par\vspace{6mm}{\centering\input{tables/#2}\par}%
  \endgroup\end{minipage}\end{adjustbox}\end{table*}}
\begin{table*}[!t]\begin{adjustbox}{max totalheight=0.95\textheight,center}\begin{minipage}{\textwidth}\begingroup\renewenvironment{table*}[1][]{}{}%
  \begin{table*}
\centering
\caption{\textbf{Full RadarGen evaluation}~\cite{radargen}\textbf{, whole scene.} Mean $\pm$ s.d.\ over keyframes. Bold: best in each setting, excluding gray rows. Gray: the original RadarGen~\cite{radargen} with its four input cameras.}
\label{tab:radar_full}
\small
\setlength{\tabcolsep}{1.8pt}
\begin{tabular}{@{}lccccccccc@{}}
\toprule
 & \multicolumn{3}{c}{Geometry} & \multicolumn{3}{c}{Attributes} & \multicolumn{3}{c}{MMD} \\
\cmidrule(lr){2-4}\cmidrule(lr){5-7}\cmidrule(l){8-10}
Method & CD-Loc$\downarrow$ & CD-Full$\downarrow$ & IoU@1m$\uparrow$ & R$\uparrow$ & P$\uparrow$ & F1$\uparrow$ & Loc$\downarrow$ & RCS$\downarrow$ & Doppler$\downarrow$ \\
\midrule
\multicolumn{10}{@{}l}{\textbf{Joint generation}} \\
\multicolumn{10}{@{}l}{\emph{First image given}} \\
S $\rightarrow$ RG & \meanstd{1.730}{0.522} & \meanstd{0.044}{0.012} & \meanstd{0.316}{0.120} & \meanstd{0.229}{0.170} & \meanstd{0.151}{0.132} & \meanstd{0.177}{0.144} & \meanstd{0.161}{0.148} & \meanstd{0.233}{0.346} & \meanstd{1.257}{1.653} \\
S $\rightarrow$ RG$^\dagger$ & \meanstd{1.656}{0.481} & \meanstd{0.043}{0.010} & \meanstd{0.329}{0.119} & \meanstd{0.229}{0.164} & \meanstd{0.148}{0.126} & \meanstd{0.175}{0.138} & \meanstd{0.166}{0.155} & \meanstd{0.174}{0.242} & \meanstd{1.338}{1.734} \\
Ours & \meanstd{\textbf{1.378}}{0.440} & \meanstd{\textbf{0.034}}{0.008} & \meanstd{\textbf{0.405}}{0.141} & \meanstd{\textbf{0.385}}{0.133} & \meanstd{\textbf{0.317}}{0.140} & \meanstd{\textbf{0.341}}{0.131} & \meanstd{\textbf{0.091}}{0.087} & \meanstd{\textbf{0.091}}{0.106} & \meanstd{\textbf{0.179}}{0.781} \\
\multicolumn{10}{@{}l}{\emph{No images given}} \\
S $\rightarrow$ RG & \meanstd{2.247}{0.754} & \meanstd{0.052}{0.013} & \meanstd{0.229}{0.097} & \meanstd{0.155}{0.140} & \meanstd{0.098}{0.098} & \meanstd{0.117}{0.110} & \meanstd{0.258}{0.218} & \meanstd{0.291}{0.388} & \meanstd{1.440}{1.720} \\
S $\rightarrow$ RG$^\dagger$ & \meanstd{2.121}{0.715} & \meanstd{0.050}{0.012} & \meanstd{0.246}{0.097} & \meanstd{0.166}{0.137} & \meanstd{0.101}{0.094} & \meanstd{0.122}{0.107} & \meanstd{\textbf{0.251}}{0.209} & \meanstd{0.253}{0.345} & \meanstd{1.433}{1.744} \\
Ours & \meanstd{\textbf{2.112}}{0.878} & \meanstd{\textbf{0.045}}{0.012} & \meanstd{\textbf{0.282}}{0.116} & \meanstd{\textbf{0.267}}{0.129} & \meanstd{\textbf{0.207}}{0.106} & \meanstd{\textbf{0.227}}{0.107} & \meanstd{\textbf{0.251}}{0.232} & \meanstd{\textbf{0.242}}{0.313} & \meanstd{\textbf{0.259}}{0.797} \\
\midrule
\multicolumn{10}{@{}l}{\textbf{Camera-to-radar}} \\
\multicolumn{10}{@{}l}{\emph{Video, boxes and text given}} \\
RG$^\dagger$ & \meanstd{1.575}{0.441} & \meanstd{0.042}{0.010} & \meanstd{0.346}{0.119} & \meanstd{0.241}{0.165} & \meanstd{0.157}{0.129} & \meanstd{0.185}{0.141} & \meanstd{0.149}{0.139} & \meanstd{0.164}{0.227} & \meanstd{1.284}{1.701} \\
Ours & \meanstd{\textbf{1.384}}{0.437} & \meanstd{\textbf{0.034}}{0.008} & \meanstd{\textbf{0.405}}{0.141} & \meanstd{\textbf{0.383}}{0.133} & \meanstd{\textbf{0.317}}{0.140} & \meanstd{\textbf{0.341}}{0.131} & \meanstd{\textbf{0.093}}{0.089} & \meanstd{\textbf{0.088}}{0.104} & \meanstd{\textbf{0.186}}{0.776} \\
\multicolumn{10}{@{}l}{\emph{Full video given}} \\
\textcolor{gray}{RG (4 cameras)} & \textcolor{gray}{\meanstd{1.482}{0.447}} & \textcolor{gray}{\meanstd{0.038}{0.010}} & \textcolor{gray}{\meanstd{0.370}{0.136}} & \textcolor{gray}{\meanstd{0.285}{0.174}} & \textcolor{gray}{\meanstd{0.207}{0.146}} & \textcolor{gray}{\meanstd{0.234}{0.154}} & \textcolor{gray}{\meanstd{0.116}{0.112}} & \textcolor{gray}{\meanstd{0.140}{0.208}} & \textcolor{gray}{\meanstd{0.956}{1.348}} \\
RG & \meanstd{1.618}{0.467} & \meanstd{0.043}{0.012} & \meanstd{0.336}{0.123} & \meanstd{0.245}{0.171} & \meanstd{0.164}{0.135} & \meanstd{0.192}{0.147} & \meanstd{0.144}{0.136} & \meanstd{0.217}{0.329} & \meanstd{1.183}{1.604} \\
Ours & \meanstd{\textbf{1.557}}{0.452} & \meanstd{\textbf{0.037}}{0.009} & \meanstd{\textbf{0.351}}{0.136} & \meanstd{\textbf{0.345}}{0.136} & \meanstd{\textbf{0.280}}{0.141} & \meanstd{\textbf{0.303}}{0.134} & \meanstd{\textbf{0.102}}{0.096} & \meanstd{\textbf{0.090}}{0.107} & \meanstd{\textbf{0.205}}{0.710} \\
\bottomrule
\end{tabular}
\end{table*}
\par\vspace{6mm}{\centering\begin{table*}
\centering
\caption{\textbf{Objects, Doppler, temporal and camera, all metrics.} Density sim.: mean $\pm$ s.d.\ over boxes. n/a: real camera. Static, Moving, Temporal: difference from real radar. The other columns are computed over the whole set. Bold: best in each setting, excluding gray rows. Gray: the original RadarGen~\cite{radargen} with its four input cameras.}
\label{tab:other_full}
\small
\setlength{\tabcolsep}{4pt}
\begin{tabular}{@{}lcccccccc@{}}
\toprule
 & \multicolumn{2}{c}{Object fidelity} & \multicolumn{2}{c}{Radar consistency} & & \multicolumn{3}{c}{Camera} \\
\cmidrule(lr){2-3}\cmidrule(lr){4-5}\cmidrule(lr){6-6}\cmidrule(l){7-9}
Method & Hit rate$\uparrow$ & Density sim.$\uparrow$ & Static$\downarrow$ & Moving$\downarrow$ & Temporal$\downarrow$ & FID$\downarrow$ & KID$\downarrow$ & FVD$\downarrow$ \\
\midrule
\multicolumn{9}{@{}l}{\textbf{Joint generation}} \\
\multicolumn{9}{@{}l}{\emph{First image given}} \\
S $\rightarrow$ RG & 0.681 & \meanstd{0.501}{0.397} & 0.590 & 0.505 & 0.857 & \textbf{11.1} & 5.21 & \textbf{122.8} \\
S $\rightarrow$ RG$^\dagger$ & 0.872 & \meanstd{0.594}{0.351} & 0.604 & 0.515 & 0.815 & \textbf{11.1} & 5.21 & \textbf{122.8} \\
Ours & \textbf{0.932} & \meanstd{\textbf{0.639}}{0.328} & \textbf{0.089} & \textbf{0.126} & \textbf{0.129} & 11.4 & \textbf{4.98} & 131.8 \\
\multicolumn{9}{@{}l}{\emph{No images given}} \\
S $\rightarrow$ RG & 0.650 & \meanstd{0.483}{0.404} & 0.621 & 0.514 & 0.882 & 33.3 & 11.95 & 385.1 \\
S $\rightarrow$ RG$^\dagger$ & 0.865 & \meanstd{0.586}{0.354} & 0.619 & 0.525 & 0.838 & 33.3 & 11.95 & 385.1 \\
Ours & \textbf{0.924} & \meanstd{\textbf{0.628}}{0.334} & \textbf{0.077} & \textbf{0.197} & \textbf{0.127} & \textbf{25.5} & \textbf{9.93} & \textbf{282.7} \\
\midrule
\multicolumn{9}{@{}l}{\textbf{Camera-to-radar}} \\
\multicolumn{9}{@{}l}{\emph{Video, boxes and text given}} \\
RG$^\dagger$ & 0.884 & \meanstd{0.595}{0.346} & 0.603 & 0.519 & 0.796 & n/a & n/a & n/a \\
Ours & \textbf{0.932} & \meanstd{\textbf{0.636}}{0.329} & \textbf{0.089} & \textbf{0.126} & \textbf{0.130} & n/a & n/a & n/a \\
\multicolumn{9}{@{}l}{\emph{Full video given}} \\
\textcolor{gray}{RG (4 cameras)} & \textcolor{gray}{0.761} & \textcolor{gray}{\meanstd{0.552}{0.379}} & \textcolor{gray}{0.537} & \textcolor{gray}{0.542} & \textcolor{gray}{0.565} & \textcolor{gray}{n/a} & \textcolor{gray}{n/a} & \textcolor{gray}{n/a} \\
RG & \textbf{0.724} & \meanstd{\textbf{0.520}}{0.390} & 0.588 & 0.515 & 0.831 & n/a & n/a & n/a \\
Ours & 0.604 & \meanstd{0.474}{0.412} & \textbf{0.041} & \textbf{0.276} & \textbf{0.115} & n/a & n/a & n/a \\
\bottomrule
\end{tabular}
\end{table*}
\par}%
  \endgroup\end{minipage}\end{adjustbox}\end{table*}
\begin{table*}[!t]\begin{adjustbox}{max totalheight=0.95\textheight,center}\begin{minipage}{\textwidth}\begingroup\renewenvironment{table*}[1][]{}{}%
  \begin{table*}
\centering
\caption{\textbf{Full RadarGen evaluation}~\cite{radargen}\textbf{, foreground.} Chamfer inside object boxes (mean $\pm$ s.d.\ over boxes) and MMD per object class. Hit rate and density similarity are in \cref{tab:other_full}. Bold: best in each setting, excluding gray rows. Gray: the original RadarGen~\cite{radargen} with its four input cameras.}
\label{tab:foreground}
\small
\setlength{\tabcolsep}{3.5pt}
\makebox[\textwidth][c]{\begin{tabular}{@{}lccccccccccc@{}}
\toprule
 & \multicolumn{2}{c}{In-box Chamfer} & \multicolumn{3}{c}{MMD car} & \multicolumn{3}{c}{MMD truck} & \multicolumn{3}{c}{MMD trailer} \\
\cmidrule(lr){2-3}\cmidrule(lr){4-6}\cmidrule(lr){7-9}\cmidrule(l){10-12}
Method & CD-Loc$\downarrow$ & CD-Full$\downarrow$ & Loc$\downarrow$ & RCS$\downarrow$ & Doppler$\downarrow$ & Loc$\downarrow$ & RCS$\downarrow$ & Doppler$\downarrow$ & Loc$\downarrow$ & RCS$\downarrow$ & Doppler$\downarrow$ \\
\midrule
\multicolumn{12}{@{}l}{\textbf{Joint generation}} \\
\multicolumn{12}{@{}l}{\emph{First image given}} \\
S $\rightarrow$ RG & \meanstd{0.874}{0.617} & \meanstd{0.072}{0.051} & 0.038 & 0.031 & 0.057 & 0.027 & 0.177 & 0.130 & 0.007 & 0.166 & 0.162 \\
S $\rightarrow$ RG$^\dagger$ & \meanstd{0.722}{0.443} & \meanstd{0.067}{0.047} & 0.048 & \textbf{0.005} & 0.053 & 0.010 & 0.084 & \textbf{0.062} & 0.005 & 0.045 & \textbf{0.061} \\
Ours & \meanstd{\textbf{0.568}}{0.369} & \meanstd{\textbf{0.057}}{0.047} & \textbf{0.013} & \textbf{0.005} & \textbf{0.007} & \textbf{0.002} & \textbf{0.005} & 0.095 & \textbf{0.002} & \textbf{0.004} & 0.138 \\
\multicolumn{12}{@{}l}{\emph{No images given}} \\
S $\rightarrow$ RG & \meanstd{0.929}{0.677} & \meanstd{0.076}{0.051} & 0.041 & 0.028 & 0.044 & 0.020 & 0.190 & 0.068 & 0.012 & 0.229 & 0.162 \\
S $\rightarrow$ RG$^\dagger$ & \meanstd{0.746}{0.496} & \meanstd{0.068}{0.046} & 0.043 & 0.009 & 0.073 & 0.008 & 0.066 & \textbf{0.023} & 0.007 & 0.075 & \textbf{0.051} \\
Ours & \meanstd{\textbf{0.582}}{0.425} & \meanstd{\textbf{0.058}}{0.047} & \textbf{0.012} & \textbf{0.008} & \textbf{0.003} & \textbf{0.002} & \textbf{0.005} & 0.073 & \textbf{0.001} & \textbf{0.011} & 0.110 \\
\midrule
\multicolumn{12}{@{}l}{\textbf{Camera-to-radar}} \\
\multicolumn{12}{@{}l}{\emph{Video, boxes and text given}} \\
RG$^\dagger$ & \meanstd{0.715}{0.456} & \meanstd{0.066}{0.045} & 0.051 & \textbf{0.004} & 0.054 & 0.004 & 0.061 & \textbf{0.020} & 0.007 & 0.059 & \textbf{0.038} \\
Ours & \meanstd{\textbf{0.571}}{0.365} & \meanstd{\textbf{0.057}}{0.047} & \textbf{0.012} & 0.007 & \textbf{0.006} & \textbf{0.002} & \textbf{0.006} & 0.086 & \textbf{0.001} & \textbf{0.006} & 0.129 \\
\multicolumn{12}{@{}l}{\emph{Full video given}} \\
\textcolor{gray}{RG (4 cameras)} & \textcolor{gray}{\meanstd{0.824}{0.591}} & \textcolor{gray}{\meanstd{0.065}{0.047}} & \textcolor{gray}{0.097} & \textcolor{gray}{0.006} & \textcolor{gray}{0.150} & \textcolor{gray}{0.026} & \textcolor{gray}{0.061} & \textcolor{gray}{0.079} & \textcolor{gray}{0.010} & \textcolor{gray}{0.069} & \textcolor{gray}{0.106} \\
RG & \meanstd{\textbf{0.850}}{0.596} & \meanstd{0.072}{0.050} & \textbf{0.050} & 0.021 & 0.079 & 0.029 & 0.120 & \textbf{0.074} & 0.014 & 0.112 & \textbf{0.112} \\
Ours & \meanstd{0.917}{0.652} & \meanstd{\textbf{0.064}}{0.049} & 0.063 & \textbf{0.001} & \textbf{0.023} & \textbf{0.011} & \textbf{0.012} & 0.078 & \textbf{0.005} & \textbf{0.021} & 0.145 \\
\bottomrule
\end{tabular}}
\end{table*}
\par\vspace{6mm}{\centering\begin{table*}
\centering
\caption{\textbf{Good and poor visibility}, scored separately: good visibility = 1710 keyframes of lit clips, poor visibility = 910 keyframes of all other clips (\cref{sec:poor_visibility}). Static, Temporal: difference from real radar. $\pm$: s.d.\ over keyframes. Downstream detection: \cref{tab:vis_det}. Fusion detection, joint generation with the first image: \ours{} 76\% $\to$ 70\% of real, cascade (S$\rightarrow$RG$^\dagger$) 45\% $\to$ 29\%. With no images given, the background is not specified, so radar fidelity (CD-Loc, IoU@1m) is only indicative. Bold: best in each setting, excluding gray rows. Gray: the original RadarGen~\cite{radargen} with its four input cameras.}
\label{tab:visibility}
\small
\setlength{\tabcolsep}{2.5pt}
\begin{adjustbox}{max width=\textwidth}
\begin{tabular}{@{}lcccccccccc@{}}
\toprule
 & \multicolumn{5}{c}{Good visibility} & \multicolumn{5}{c}{Poor visibility} \\
\cmidrule(lr){2-6}\cmidrule(l){7-11}
Method & CD-Loc$\downarrow$ & IoU@1m$\uparrow$ & Doppler MMD$\downarrow$ & Static$\downarrow$ & Temporal$\downarrow$ & CD-Loc$\downarrow$ & IoU@1m$\uparrow$ & Doppler MMD$\downarrow$ & Static$\downarrow$ & Temporal$\downarrow$ \\
\midrule
\multicolumn{11}{@{}l}{\textbf{Joint generation}} \\
\multicolumn{11}{@{}l}{\emph{First image given}} \\
S $\rightarrow$ RG & \meanstdv{1.687}{0.532} & \meanstdv{0.333}{0.125} & \meanstdv{1.215}{1.672} & 0.569 & 0.778 & \meanstdv{1.810}{0.491} & \meanstdv{0.283}{0.102} & \meanstdv{1.350}{1.614} & 0.635 & 1.005 \\
S $\rightarrow$ RG$^\dagger$ & \meanstdv{1.631}{0.499} & \meanstdv{0.342}{0.123} & \meanstdv{1.329}{1.765} & 0.587 & 0.757 & \meanstdv{1.704}{0.441} & \meanstdv{0.303}{0.106} & \meanstdv{1.367}{1.674} & 0.638 & 0.923 \\
Ours & \meanstdv{\textbf{1.363}}{0.461} & \meanstdv{\textbf{0.412}}{0.147} & \meanstdv{\textbf{0.238}}{0.959} & \textbf{0.088} & \textbf{0.129} & \meanstdv{\textbf{1.406}}{0.397} & \meanstdv{\textbf{0.392}}{0.128} & \meanstdv{\textbf{0.068}}{0.107} & \textbf{0.091} & \textbf{0.127} \\
\multicolumn{11}{@{}l}{\emph{No images given}} \\
S $\rightarrow$ RG & \meanstdv{2.274}{0.771} & \meanstdv{0.230}{0.098} & \meanstdv{1.619}{1.839} & 0.622 & 0.850 & \meanstdv{2.197}{0.717} & \meanstdv{0.226}{0.096} & \meanstdv{1.120}{1.416} & 0.622 & 0.942 \\
S $\rightarrow$ RG$^\dagger$ & \meanstdv{\textbf{2.148}}{0.720} & \meanstdv{0.246}{0.096} & \meanstdv{1.606}{1.864} & 0.619 & 0.817 & \meanstdv{2.070}{0.704} & \meanstdv{0.245}{0.097} & \meanstdv{1.124}{1.441} & 0.623 & 0.878 \\
Ours & \meanstdv{2.204}{0.924} & \meanstdv{\textbf{0.278}}{0.116} & \meanstdv{\textbf{0.326}}{0.963} & \textbf{0.080} & \textbf{0.133} & \meanstdv{\textbf{1.940}}{0.756} & \meanstdv{\textbf{0.291}}{0.114} & \meanstdv{\textbf{0.132}}{0.244} & \textbf{0.073} & \textbf{0.114} \\
\midrule
\multicolumn{11}{@{}l}{\textbf{Camera-to-radar}} \\
\multicolumn{11}{@{}l}{\emph{Video, boxes and text given}} \\
RG$^\dagger$ & \meanstdv{1.539}{0.440} & \meanstdv{0.360}{0.124} & \meanstdv{1.297}{1.729} & 0.589 & 0.746 & \meanstdv{1.643}{0.434} & \meanstdv{0.319}{0.104} & \meanstdv{1.269}{1.645} & 0.631 & 0.891 \\
Ours & \meanstdv{\textbf{1.366}}{0.459} & \meanstdv{\textbf{0.412}}{0.146} & \meanstdv{\textbf{0.247}}{0.952} & \textbf{0.089} & \textbf{0.131} & \meanstdv{\textbf{1.418}}{0.391} & \meanstdv{\textbf{0.390}}{0.128} & \meanstdv{\textbf{0.072}}{0.116} & \textbf{0.088} & \textbf{0.130} \\
\multicolumn{11}{@{}l}{\emph{Full video given}} \\
\textcolor{gray}{RG (4 cameras)} & \textcolor{gray}{\meanstdv{1.378}{0.411}} & \textcolor{gray}{\meanstdv{0.401}{0.137}} & \textcolor{gray}{\meanstdv{0.854}{1.394}} & \textcolor{gray}{0.499} & \textcolor{gray}{0.505} & \textcolor{gray}{\meanstdv{1.679}{0.445}} & \textcolor{gray}{\meanstdv{0.312}{0.113}} & \textcolor{gray}{\meanstdv{1.147}{1.236}} & \textcolor{gray}{0.616} & \textcolor{gray}{0.677} \\
RG & \meanstdv{1.563}{0.469} & \meanstdv{0.354}{0.128} & \meanstdv{1.196}{1.650} & 0.570 & 0.756 & \meanstdv{1.721}{0.445} & \meanstdv{0.302}{0.105} & \meanstdv{1.171}{1.509} & 0.626 & 0.972 \\
Ours & \meanstdv{\textbf{1.517}}{0.464} & \meanstdv{\textbf{0.365}}{0.144} & \meanstdv{\textbf{0.253}}{0.867} & \textbf{0.050} & \textbf{0.115} & \meanstdv{\textbf{1.632}}{0.418} & \meanstdv{\textbf{0.326}}{0.113} & \meanstdv{\textbf{0.116}}{0.170} & \textbf{0.022} & \textbf{0.115} \\
\bottomrule
\end{tabular}
\end{adjustbox}
\end{table*}
\par}%
  \endgroup\end{minipage}\end{adjustbox}\end{table*}
\begin{table*}
\centering
\caption{\textbf{Ablations}, all metrics (\cref{tab:ablation}). All rows are trained for 60k updates. Static, Moving, Temporal: difference from real radar. \textcolor{abworse}{Red}: worse than Ours in the same block.}
\label{tab:ablation_full}
\small
\setlength{\tabcolsep}{4pt}
\begin{tabular}{@{}lcccccccccc@{}}
\toprule
 & \multicolumn{3}{c}{Radar fidelity} & \multicolumn{2}{c}{Object fidelity} & \multicolumn{2}{c}{MMD} & \multicolumn{3}{c}{Radar consistency} \\
\cmidrule(lr){2-4}\cmidrule(lr){5-6}\cmidrule(lr){7-8}\cmidrule(lr){9-11}
Method & CD-Loc$\downarrow$ & IoU@1m$\uparrow$ & F1$\uparrow$ & Hit rate$\uparrow$ & Density sim.$\uparrow$ & RCS$\downarrow$ & Doppler$\downarrow$ & Static$\downarrow$ & Moving$\downarrow$ & Temporal$\downarrow$ \\
\midrule
\multicolumn{11}{@{}l}{\emph{Joint generation, first image given}} \\
Ours (60k) & 1.420 & 0.398 & 0.333 & 0.928 & 0.631 & 0.093 & 0.162 & 0.089 & 0.149 & 0.109 \\
w/o \georope{} & \textcolor{abworse}{1.421} & \textcolor{abworse}{0.395} & \textcolor{abworse}{0.332} & 0.935 & 0.633 & 0.087 & 0.155 & 0.085 & \textcolor{abworse}{0.158} & 0.102 \\
Raw Doppler & \textcolor{abworse}{1.429} & \textcolor{abworse}{0.397} & \textcolor{abworse}{0.307} & 0.934 & \textcolor{abworse}{0.630} & \textcolor{abworse}{0.094} & \textcolor{abworse}{0.455} & \textcolor{abworse}{0.284} & \textcolor{abworse}{0.166} & 0.099 \\
w/o $\mu$-law & 1.393 & 0.404 & 0.337 & 0.934 & 0.639 & 0.084 & \textcolor{abworse}{0.331} & 0.048 & 0.118 & \textcolor{abworse}{0.113} \\
Ours as cascade & \textcolor{abworse}{1.456} & \textcolor{abworse}{0.388} & \textcolor{abworse}{0.326} & \textcolor{abworse}{0.926} & \textcolor{abworse}{0.627} & \textcolor{abworse}{0.102} & \textcolor{abworse}{0.164} & 0.086 & \textcolor{abworse}{0.166} & 0.104 \\
\midrule
\multicolumn{11}{@{}l}{\emph{Camera-to-radar, full video given}} \\
Ours (60k) & 1.586 & 0.348 & 0.301 & 0.614 & 0.481 & 0.090 & 0.184 & 0.053 & 0.259 & 0.105 \\
w/o \georope{} & \textcolor{abworse}{1.606} & \textcolor{abworse}{0.342} & \textcolor{abworse}{0.298} & \textcolor{abworse}{0.567} & \textcolor{abworse}{0.457} & 0.085 & 0.181 & 0.051 & \textcolor{abworse}{0.299} & 0.096 \\
Raw Doppler & \textcolor{abworse}{1.600} & \textcolor{abworse}{0.346} & \textcolor{abworse}{0.268} & \textcolor{abworse}{0.610} & \textcolor{abworse}{0.478} & \textcolor{abworse}{0.100} & \textcolor{abworse}{0.485} & \textcolor{abworse}{0.393} & 0.256 & 0.098 \\
w/o $\mu$-law & 1.562 & 0.353 & 0.302 & 0.619 & 0.486 & 0.086 & \textcolor{abworse}{0.362} & 0.013 & 0.249 & 0.103 \\
\bottomrule
\end{tabular}
\end{table*}

\begin{table*}
\centering
\caption{\textbf{Ablations under good and poor visibility}, scored separately (\cref{tab:ablation}): good visibility = 1710 keyframes of lit clips, poor visibility = 910 keyframes of all other clips. \textcolor{abworse}{Red}: worse than Ours.}
\label{tab:ablation_vis}
\small
\setlength{\tabcolsep}{3.5pt}
\begin{tabular}{@{}lcccccccc@{}}
\toprule
 & \multicolumn{4}{c}{Good visibility} & \multicolumn{4}{c}{Poor visibility} \\
\cmidrule(lr){2-5}\cmidrule(lr){6-9}
Method & CD-Loc$\downarrow$ & F1$\uparrow$ & Hit rate$\uparrow$ & Doppler MMD$\downarrow$ & CD-Loc$\downarrow$ & F1$\uparrow$ & Hit rate$\uparrow$ & Doppler MMD$\downarrow$ \\
\midrule
\multicolumn{9}{@{}l}{\emph{Joint generation, first image given}} \\
Ours & 1.404 & 0.342 & 0.913 & 0.212 & 1.449 & 0.317 & 0.951 & 0.067 \\
w/o \georope{} & \textcolor{abworse}{1.408} & 0.342 & 0.923 & 0.200 & 1.445 & \textcolor{abworse}{0.314} & 0.953 & \textcolor{abworse}{0.070} \\
Raw Doppler & \textcolor{abworse}{1.419} & \textcolor{abworse}{0.315} & 0.919 & \textcolor{abworse}{0.508} & 1.447 & \textcolor{abworse}{0.291} & 0.957 & \textcolor{abworse}{0.356} \\
w/o $\mu$-law & 1.386 & 0.345 & 0.919 & \textcolor{abworse}{0.421} & 1.405 & 0.324 & 0.956 & \textcolor{abworse}{0.162} \\
Ours as cascade & \textcolor{abworse}{1.422} & \textcolor{abworse}{0.338} & \textcolor{abworse}{0.909} & \textcolor{abworse}{0.214} & \textcolor{abworse}{1.521} & \textcolor{abworse}{0.304} & 0.951 & \textcolor{abworse}{0.070} \\
\midrule
\multicolumn{9}{@{}l}{\emph{Camera-to-radar, full video given}} \\
Ours & 1.544 & 0.316 & 0.616 & 0.227 & 1.664 & 0.273 & 0.610 & 0.101 \\
w/o \georope{} & \textcolor{abworse}{1.557} & 0.316 & \textcolor{abworse}{0.583} & 0.220 & \textcolor{abworse}{1.697} & \textcolor{abworse}{0.264} & \textcolor{abworse}{0.542} & \textcolor{abworse}{0.109} \\
Raw Doppler & \textcolor{abworse}{1.563} & \textcolor{abworse}{0.282} & 0.618 & \textcolor{abworse}{0.523} & \textcolor{abworse}{1.668} & \textcolor{abworse}{0.242} & \textcolor{abworse}{0.599} & \textcolor{abworse}{0.412} \\
w/o $\mu$-law & 1.528 & 0.316 & 0.632 & \textcolor{abworse}{0.464} & 1.627 & 0.276 & \textcolor{abworse}{0.600} & \textcolor{abworse}{0.170} \\
\bottomrule
\end{tabular}
\end{table*}

\end{document}